%% file: main.tex
\documentclass[10pt,twocolumn,letterpaper]{article}
\usepackage[pagenumbers]{cvpr}
\makeatletter
\patchcmd{\@maketitle}{\vskip .375in}{\vskip .30in}{}{}
\patchcmd{\@maketitle}{\vspace*{24pt}}{\vspace*{12pt}}{}{}
\patchcmd{\abstract}{\vspace*{12pt}}{\vspace*{8pt}}{}{}
\makeatother

\usepackage{graphicx}
\usepackage{fontawesome5}
\usepackage{amsmath}
\usepackage{amssymb}
\usepackage{amsthm}
\usepackage{algorithm}
\usepackage{algpseudocode}
\usepackage{booktabs}
\usepackage{siunitx}
\usepackage{multirow}
\usepackage{xcolor}
\usepackage{tikz}
\usetikzlibrary{arrows.meta,calc,positioning}

\definecolor{paperblue}{HTML}{356AE6}
\definecolor{papergreen}{HTML}{1F9D74}
\definecolor{paperred}{HTML}{D95C5C}
\definecolor{paperorange}{HTML}{D99032}
\definecolor{papergray}{HTML}{667085}
\definecolor{paperlight}{HTML}{E9EEF6}

\extrafloats{60}

\def\confName{CVPR}
\def\confYear{2027}
\definecolor{cvprblue}{rgb}{0.21,0.49,0.74}
\usepackage[pagebackref,breaklinks,colorlinks,allcolors=cvprblue]{hyperref}
\usepackage{placeins}

\newcommand{\ours}{\textsc{TAP3R}}

\usepackage{makecell,adjustbox,tabularx}
\newcommand{\rdecay}{\ensuremath{r_{\ours}}}

\newcommand{\settab}[1]{}   %
\newsavebox\tabbox
\newcommand{\placetable}[1]{%
  \ifdim\wd\tabbox>1.25\columnwidth
    \begin{table*}[t]\centering#1\par\adjustbox{max width=\textwidth,max totalheight=0.8\textheight}{\usebox\tabbox}\end{table*}%
  \else
    \begin{table}[!tb]\centering#1\par\adjustbox{max width=\columnwidth,max totalheight=0.8\textheight}{\usebox\tabbox}\end{table}%
  \fi}
\usepackage{xcolor}

\makeatletter
\let\inputtabularbody\@@input
\makeatother

\title{\ours{}: Temporal Annealing of Pacing for Recurrent 3D Reconstruction}
\input{authors}

\begin{document}

\raggedbottom
\AddToHookNext{shipout/after}{\flushbottom}

\twocolumn[{%
\renewcommand\twocolumn[1][]{#1}%
\maketitle
\vspace{-35pt}
\begin{center}
  \captionsetup{type=figure}
  \includegraphics[width=\textwidth]{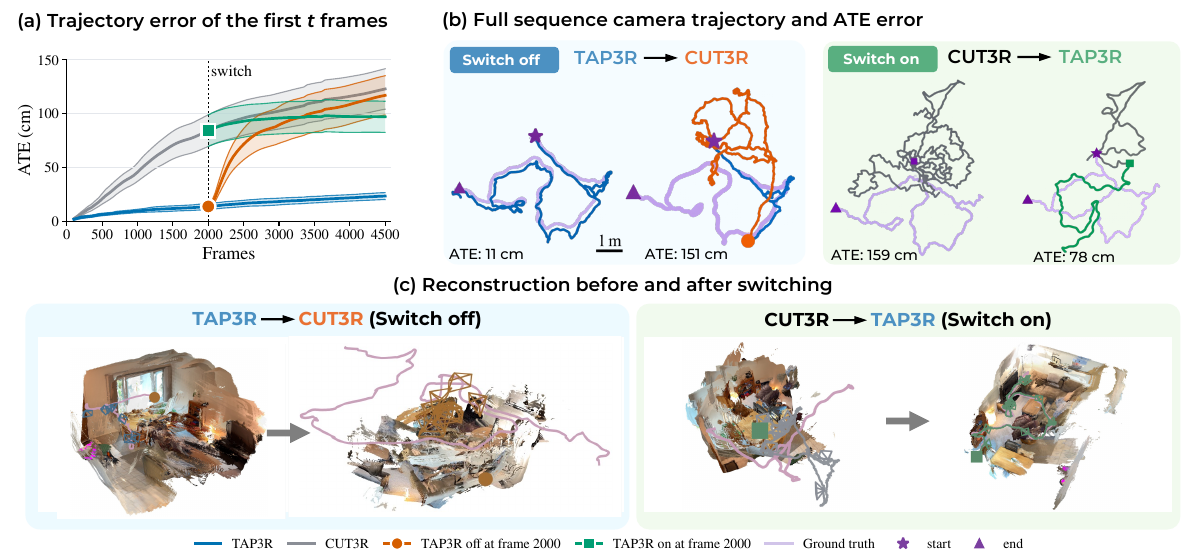}
  \captionof{figure}{
    \textbf{Switching \ours{} off and on mid-stream.}
    At frame 2000, we switch from \ours{} to CUT3R (blue group)
    or from CUT3R to \ours{} (green group).
    \textbf{(a)} Mean ATE of the first $t$ frames across 47
    ScanNet++ streams at 60\,fps, with 95\% confidence intervals.
    Each sequence prefix is independently Sim(3)-aligned.
    \textbf{(b)} Full-sequence camera trajectories on one
    representative stream, anchored to ground truth at the first frame.
    \textbf{(c)} Reconstructions from frames before and after
    switching, using the predicted pointmaps and output poses.
    Each temporal segment is independently Sim(3)-aligned
    to ground truth.
    }
  \label{fig:switch}
\end{center}%
\vspace{10pt} 
}]

\begin{abstract}\input{sections/abstract/abstract_v3}\end{abstract}

\addtocontents{toc}{\protect\setcounter{tocdepth}{0}}
\input{sections/intro/intro_v3}

\input{sections/related_work/v4}

\input{sections/method/method_v5}

\input{sections/results/results_v4}   %

\input{sections/conclusion_v2}

\newpage
{
\small
\bibliographystyle{ieeenat_fullname}
\bibliography{references}
}

\input{supplementary}

\end{document}

%% file: authors.tex
\author{%
  Yichuan Deng\textsuperscript{1,*,\ensuremath{\ddagger}}\quad
  Mohan Cao\textsuperscript{1,*}\quad
  Xiuyuan Wu\textsuperscript{1,*}\quad
  Wenqi Wang\textsuperscript{2}\\
  Huayu Wang\textsuperscript{1}\quad
  Yuguang Li\textsuperscript{1,*,\ensuremath{\dagger}}\quad
  Zixuan Liu\textsuperscript{1,*,\ensuremath{\dagger}}\quad
  Linda Shapiro\textsuperscript{1,*,\ensuremath{\dagger}}\\[0.4em]
  {\normalsize
    \textsuperscript{1}University of Washington\quad
    \textsuperscript{2}Boston University}\\[0.2em]
  {\small
    \textsuperscript{*}Equal contribution.\quad
    \textsuperscript{\ensuremath{\dagger}}Joint advising.}\\[0.2em]{\small
  \textsuperscript{\ensuremath{\ddagger}}Corresponding author:
  \href{mailto:ycdeng@cs.washington.edu}{ycdeng@cs.washington.edu}}\\[0.2em]
{\small
  \href{https://sgethan.github.io/research/tap3r}
    {\faGlobe\ Project Page}
  \qquad
  \href{https://github.com/SGEthan/tap3r}
    {\faGithub\ Code}
}%
}

%% file: sections/abstract/abstract_v3.tex
Streaming 3D reconstruction requires recurrent models to integrate new observations while retaining geometric information from earlier frames. Repeated strong updates to a fixed-size latent state can erode this accumulated evidence, leading to trajectory drift over long sequences.
We find that the preferred memory write rate decreases with sequence horizon, and that its overall magnitude matters more than its allocation across tokens on long indoor streams. Motivated by these findings, we introduce \ours, a training-free streaming reconstruction method with slow and fast recurrent states. A calibrated temporal write rate annealing schedule reduces the slow state's write rate as observations accumulate to preserve geometric context, while a discrepancy-adaptive fast state tracks local motion. Gated pose fusion combines fast relative motion with the slow-state pose reference to maintain global consistency and accurate local tracking. Both states share a frozen backbone but are updated independently. The annealing schedule can also control the mean write rate of existing adaptive gates while preserving their token-wise ordering.
On held-out ScanNet++~\cite{yeshwanth2023scannetpp} at 60\,fps and 4,500 frames, \ours{} achieves 0.225\,m absolute trajectory error (ATE) compared with 1.070\,m for TTT3R~\cite{chen2025ttt3r}. Compared with its slow state alone, it reduces rotational relative pose error (RPE) from $2.246^\circ$ to $0.658^\circ$ while retaining comparable trajectory accuracy.

%% file: sections/intro/intro_v3.tex
\section{Introduction}
\label{sec:intro}

Streaming 3D reconstruction predicts camera poses and scene geometry as frames arrive \cite{wang2025cut3r, wang2025spann3r}, supporting applications such as robotics and augmented reality. Recurrent models maintain scene information in a fixed-size latent state without storing past frames \cite{wang2025cut3r}. At each frame, the decoder predicts a candidate state, and a write rate controls how much of it is blended into the existing memory\cite{chen2025ttt3r}. Repeated strong updates can erode geometric information accumulated from earlier frames, leading to trajectory drift over long sequences.

Existing methods adapt memory updates based on the content and reliability of incoming observations~\cite{chen2025ttt3r,ren2026stateupdate,jin2026filt3r,li2026recal3r}. We investigate a central question: \textit{as more frames arrive, how should the overall strength of each memory update change?} 
First, we find that the preferred constant write rate decreases with sequence horizon. On held-out ScanNet++~\cite{yeshwanth2023scannetpp}, the best tested constant rate falls more than sevenfold from 100 to 3,000 frames, with a similar trend observed across different horizons on the same ScanNet~\cite{dai2017scannet} training scenes. Second, no single fixed rate serves both short and long sequences. Decreasing the rate over time avoids the long-horizon failure of a high rate, and the annealing schedule has the lowest error at the longest horizon on ScanNet++, TUM RGB-D \cite{sturm2012benchmark}, and ARKitScenes \cite{baruch2021arkitscenes}. Third, the overall write strength matters more than its allocation across state tokens on long indoor streams. At 3,000 frames, lowering TTT3R's~\cite{chen2025ttt3r} mean write rate while preserving token ordering reduces trajectory error by 75.1\%, while making the updates uniform at the same mean yields only a further 8\% reduction. Together, these findings motivate explicit horizon-dependent scheduling of overall write strength, which can also be applied to existing content-adaptive update methods.

Motivated by these findings, we introduce \ours{}, a training-free method for streaming 3D reconstruction built around write-rate annealing. Within \ours{}, the annealing schedule gradually reduces the slow state's write rate as observations accumulate, without knowing the final sequence length. This preserves geometric context, but the slow pose readout can still jump between consecutive frames~(Fig.~\ref{fig:twostate_case}). A discrepancy-adaptive fast state therefore tracks local motion. Pose fusion propagates the previous fused pose using relative motion from the fast state, then corrects it toward the slow-state pose when their rotational discrepancy is within a threshold. Both states share a frozen CUT3R \cite{wang2025cut3r} backbone but maintain separate memories. The same annealing schedule can also control the mean write rate of existing token-adaptive gates.

On held-out ScanNet++ at 60\,fps and 4,500 frames, \ours{} achieves 0.225\,m ATE, compared with 1.070\,m for TTT3R and 0.767\,m for ReCal3R~\cite{li2026recal3r}. Compared with its slow state alone, \ours{} reduces rotational RPE from $2.246^\circ$ to $0.658^\circ$ while retaining comparable trajectory accuracy (0.228\,m ATE for the slow state).
Our contributions are:

\begin{itemize}
\item \textbf{Horizon-dependent write rates.} We show that on indoor streams, the preferred constant write rate generally decreases with sequence horizon and no single fixed rate suits both short and long streams, whereas decreasing schedules avoid the long-horizon failure of a short-stream rate. Rate-matched experiments further show that overall write strength matters more than its allocation across tokens.

\item \textbf{\ours{}.} We introduce a training-free streaming reconstruction method that combines the annealing schedule with fast local tracking and causal pose fusion. It preserves long-horizon trajectory accuracy while reducing local rotation error with a frozen backbone; the annealing schedule can also control the mean write rate of existing token gates.
\end{itemize}

%% file: sections/related_work/v4.tex
\section{Related Work}
\label{sec:related_work}

\noindent{\bf Feed-forward and streaming reconstruction.}
DUSt3R~\cite{wang2024dust3r} formulates uncalibrated reconstruction as pointmap prediction. MASt3R~\cite{leroy2024mast3r} grounds dense matching in reconstructed geometry, while MV-DUSt3R+~\cite{tang2025mvdust3r} and Fast3R~\cite{yang2025fast3r} extend prediction to multiple views. VGGT~\cite{wang2025vggt} unifies pose, depth, pointmap, and track prediction, and VGGT-$\Omega$~\cite{wang2026vggtomega} scales the model and data regime. Streaming models integrate observations as frames arrive: Spann3R~\cite{wang2025spann3r} uses spatial memory, CUT3R~\cite{wang2025cut3r} maintains a fixed-size recurrent state, and Point3R~\cite{wu2025point3r} and StreamVGGT~\cite{zhuo2025streamvggt} explore spatial pointers and causal attention. MUSt3R~\cite{cabon2025mustr3r} extends multi-view prediction with a multi-layer memory, while WinT3R~\cite{li2025wint3r} combines a local window with a camera-token pool. MASt3R-SLAM~\cite{murai2025mast3rslam} combines a reconstruction prior with tracking, local fusion, loop closure, and global optimization.

\noindent{\bf Controlling recurrent writes.}
TTT3R~\cite{chen2025ttt3r} derives token-wise update rates from cross-attention. FILT3R~\cite{jin2026filt3r} propagates per-token variance and estimates process noise from temporal drift, allowing its gain to contract as evidence accumulates and reopen as the scene changes. AFG~\cite{ren2026stateupdate} scales token-wise gates using frame novelty. ReCal3R~\cite{li2026recal3r} combines state deviation and attention entropy to interpolate between conservative and candidate rates, and observes that the preferred fallback rate depends on sequence horizon. TTSA3R~\cite{zheng2026ttsa3r} uses temporal and spatial quality; Info3R~\cite{baek2026info3r} adjusts a frame-wide rate from redundancy and informativeness; and MeMix~\cite{dong2026memix} selects memory patches for replacement. BAT3R~\cite{li2026bat3r} uses recursive Bayesian inference to protect consolidated state regions. Evaluations also include constant write scales, fixed-gain moving averages, and sparse update schedules~\cite{ren2026stateupdate,chen2025ttt3r,jin2026filt3r}.

\noindent{\bf Fast-weight memory and local tracking.}
Test-time training~\cite{sun2020testtimetraining} adapts parameters using a self-supervised objective; Test3R~\cite{yuan2025test3r} applies it to visual prompts for geometric consistency. Fast-weight models treat the carried state as an online learner, with the update rate controlling adaptation and forgetting~\cite{schmidhuber1992fastweights,schlag2021linear,sun2025tttlayers}. Longhorn~\cite{liu2024longhorn}, Titans~\cite{behrouz2025titans}, and Gated Delta Networks~\cite{yang2025gateddelta} develop state updates around online learning, step sizes, and forgetting. TTT3R~\cite{chen2025ttt3r} adopts this interpretation to update CUT3R's state without backpropagation. Scal3R~\cite{xie2026scal3r} adds test-time-trained memory to VGGT and synchronizes updates across overlapping chunks, while LoGeR~\cite{zhang2026loger} links video chunks through fast weights for long-range context and sliding-window attention for adjacent chunks. Mem3R~\cite{liu2026mem3r} combines implicit pose memory with an explicit geometric state. OnlineX~\cite{xia2026onlinex} separates an active state refreshed for local geometry from a stable state accumulating global structure. Additional related work appears in supplementary materials.

%% file: sections/method/method_v5.tex
\section{Problem Statement}
\label{sec:problem_setting}

We consider online 3D reconstruction from a stream of unposed RGB images $I_0,I_1,\ldots$ of unknown length. For each incoming frame $I_t$, the objective is to estimate its camera pose $T_t \in SE(3)$ and a dense camera-frame pointmap $P_t$. Together, these predictions allow the observed scene geometry to be reconstructed in a common world coordinate system.

Following CUT3R \cite{wang2025cut3r}, we consider recurrent models that integrate incoming observations into a fixed-size latent state $H_t$, without retaining previous images or accessing future frames. The model weights remain frozen throughout inference.

The challenge is to preserve accumulated geometric information over long sequences while remaining responsive to new observations. In particular, maintaining global trajectory consistency and accurate local camera motion imposes competing requirements on recurrent memory updates.

\section{Analyzing Horizon-Dependent Write Rates}

\label{sec:write_rate_analysis}

We investigate how memory write rates affect reconstruction accuracy as observations accumulate. Given a stored state $H_{t-1}$ and a candidate state $\widetilde{H}_t$ predicted from the current frame, recurrent memory can be updated at each state token $i$ as
\begin{equation}
    H_{t,i} = (1-r_{t,i})H_{t-1,i}
    + r_{t,i}\widetilde{H}_{t,i},
    \label{eq:memory_update}
\end{equation}
where $r_{t,i}\in[0,1]$ controls the update strength. CUT3R~\cite{wang2025cut3r} fully replaces the state $r_{t,i}=1$, whereas gated methods such as TTT3R~\cite{chen2025ttt3r} assign token-specific rates. We distinguish the overall write strength, $\bar r_t=\frac{1}{N}\sum_i r_{t,i}$, from its allocation across tokens.

\begin{figure*}[t]
  \centering
  \includegraphics[width=\textwidth]{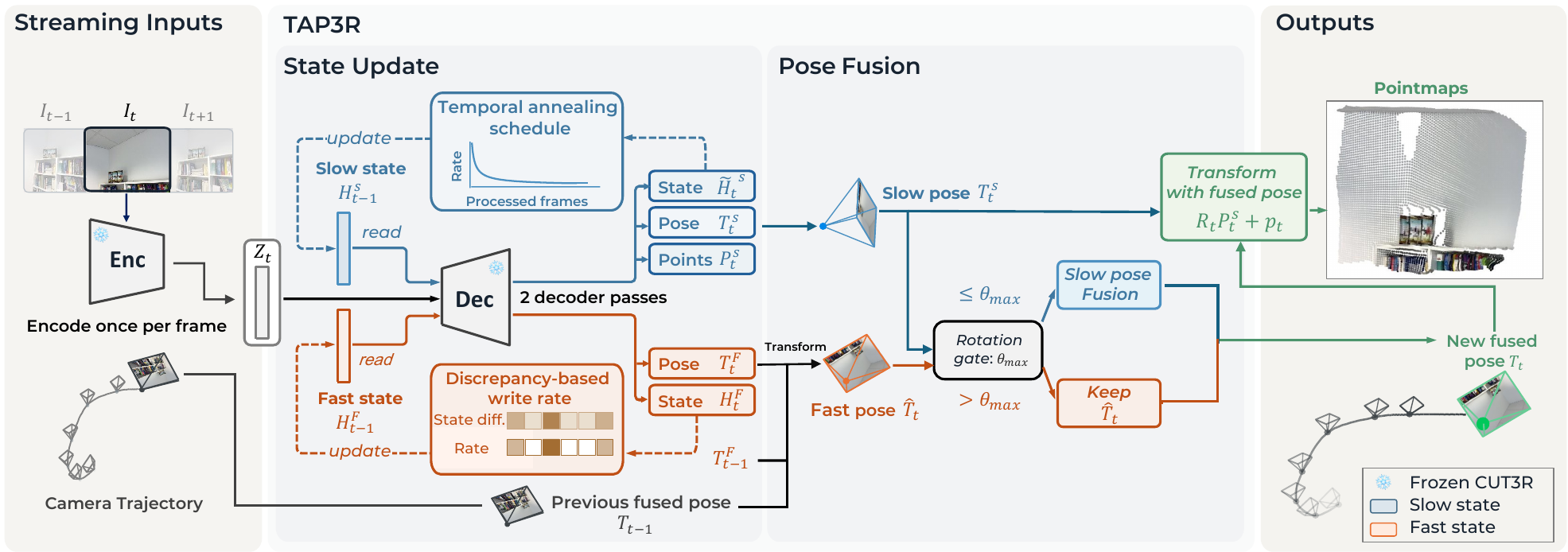}
  \caption{\textbf{Method overview.}
  \ours{} encodes each incoming frame once and updates slow and fast memories through a shared frozen decoder, using decaying and discrepancy-dependent write rates, respectively. Pose fusion combines fast-state relative motion with the slow-state pose reference, using a rotation-consistency gate. The fused poses define the output trajectory and transform slow-state point maps into world coordinates.}
  \label{fig:method_overview}
\end{figure*}

We evaluate trajectory ATE over sequence prefixes of length $T$, where $T$ is the number of processed frames. We first sweep uniform constant rates $r_{t,i}=r$ to identify the preferred rate for each horizon. We then compare decreasing schedules, including the annealing schedule, with two fixed rates: 0.10, suited to short streams, and 0.04, the constant with the smallest worst-case regret on ScanNet training sequences at strides 1 and 3, between 100 and 4,500 frames. Regret is the excess ATE over the best constant at the same stride and length. See supplementary material for more details.

\noindent\textbf{Finding 1: Preferred write rates decrease with horizon.}
Table~\ref{tab:write_rate_horizon} shows that longer indoor streams generally favor smaller constant rates. On ScanNet training sequences at stride 1, the preferred rate falls almost fourfold from 100 to 3,000 frames. The trend is also observed on TUM-dyn, although it is less consistent across datasets and sampling strides.

\input{sections/tables_main/rate_analysis/horizon_rate_v2}

\noindent\textbf{Finding 2: Decreasing write rates benefit longer streams.}
We compare fixed and decreasing write rates on ScanNet++, TUM RGB-D static, and ARKitScenes, and report in Table~\ref{tab:write_rate_schedules}. The fixed rate of 0.10 loses accuracy as streams grow longer, while 0.04 performs worst at 100 frames. All decreasing schedules outperform 0.10 at the longest horizon and 0.04 at 100 frames. Our annealing schedule achieves the lowest ATE at the longest horizon on all three datasets, without losing accuracy at 100 frames.

\input{sections/tables_main/rate_analysis/schedule_shapes_v2}

\noindent\textbf{Finding 3: Overall write strength dominates token allocation in our experiments.}
We disentangle mean write-rate control from per-token allocation across four adaptive gates, see Table~\ref{tab:write_level_allocation}. On indoor streams, setting the mean write rate to $\rdecay(t)$ reduces relative ATE to 0.540 on average while preserving each gate's token allocation. Making the allocation uniform at the original mean rate has little effect 1.006. Thus, controlling overall write strength accounts for most of the improvement.

\input{sections/tables_main/write_level_vs_token_split_v2}

Together, these findings motivate explicit horizon-dependent control of write strength in recurrent reconstruction. We introduce TAP3R in the following section.

\section{\ours{}: Horizon-Dependent Memory and Local Tracking}
\label{sec:method}

Motivated by the analysis in Sec.~\ref{sec:write_rate_analysis}, we introduce \ours{}, a training-free method that combines horizon-dependent memory updates with local camera tracking. As shown in Fig.~\ref{fig:method_overview}, \ours{} maintains two independent recurrent states: a slow state that preserves accumulated geometric information through decreasing write rates, and a fast state that adapts to recent observations. Each incoming frame is encoded once, and both states are processed through separate passes of the same frozen CUT3R decoder and prediction heads~\cite{wang2025cut3r}. Their pose predictions are combined through gated fusion, while the slow state's camera-frame pointmaps are placed in world coordinates using the fused poses.

\subsection{Horizon-Dependent Slow-State Updates}

The empirical findings in Sec.~\ref{sec:write_rate_analysis} suggest that memory updates should become more conservative as observations accumulate. Rather than selecting a fixed write rate for a particular sequence length, we use the annealing schedule based on the number of processed frames, without requiring knowledge of the final horizon.

\begin{figure*}[t]\centering
\includegraphics[width=\textwidth]{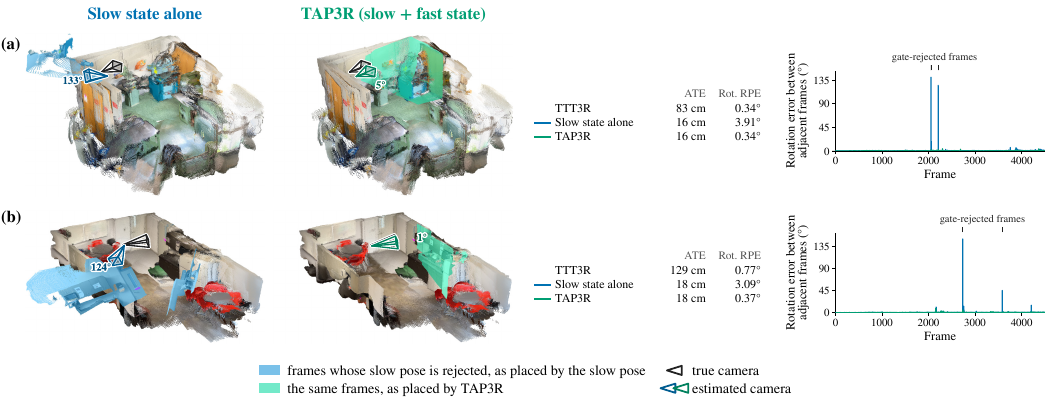}
\caption[Slow state alone versus \ours{}]{\textbf{Why \ours{} needs the fast state.} Where the gate rejects the slow pose, the slow state alone misplaces the camera and its geometry; \ours{} does not. Angles: rotation of the drawn camera from the true one. Both columns use the same point maps; only the poses differ.}
  \vspace{-8pt}
\label{fig:twostate_case}
\end{figure*}

For the slow state $H_t^S$, we apply a uniform write rate across all tokens using the update rule in Eq.~\eqref{eq:memory_update}, the proposed temporal write-rate annealing function
\begin{align}
    r^S_{t,i} =&~ r_{\mathrm{\ours{}}}(t) \notag\\
    :=&~ \max\left\{
        r_{\min},
        r_0\left(1+\frac{t}{\tau}\right)^{-\beta}
    \right\}, \quad t\geq 1.
    \label{eq:decay_schedule}
\end{align}
The first frame uses a full write to initialize memory. Thereafter, $r_0$ controls the initial write strength, $\tau$ determines the decay timescale, and $\beta$ controls how rapidly the rate decreases. The positive floor $r_{\min}$ allows continued adaptation at long horizons.

We calibrate the annealing schedule on ScanNet training sequences across multiple sampling strides and horizons, obtaining $r_0=0.17$, $\tau=100$, $\beta=0.75$, and $r_{\min}=0.01$. These parameters remain fixed during evaluation; the calibration procedure is provided in the supplementary material.

\noindent\textbf{Compatibility with existing gates.}
The same schedule can also control the overall write strength of an existing token-adaptive gate. Given its original rates $g_{t,i}\in(0,1)$, we apply a shared logit shift:
\begin{align}
  r_{t,i}=\sigma\!\left(\operatorname{logit}(g_{t,i})+b_t\right), 
  \qquad \bar r_t=r_{\mathrm{\ours{}}}(t).
  \label{eq:gate_plugin}
\end{align}
where $b_t$ is chosen to match the target mean rate. This preserves the original token ordering while imposing the horizon-dependent write strength.

\subsection{Adaptive Fast-State Updates}
\label{sec:fast_state}

Conservative slow-state updates preserve long-horizon geometric context but can produce abrupt errors in frame-to-frame pose estimates, as is shown in Fig.~\ref{fig:twostate_case}. To maintain accurate local tracking without increasing the slow state's write rate, \ours{} maintains an independent fast state.

The fast state uses the discrepancy between each candidate
token and its stored value to determine its write rate.
For each token $i$, we compute
$e_{t,i}=\|\tilde H^F_{t,i}-H^F_{t-1,i}\|_2$,
with mean discrepancy
$\bar e_t=\frac{1}{N}\sum_i e_{t,i}$.
The token-wise write rate is then
\begin{equation}
r^F_{t,i} =
\operatorname{clip}\left(
r^F \frac{e_{t,i}}{\max(\bar e_t,\epsilon)},
r^F_{\min},r^F_{\max}
\right).
\end{equation}

Normalizing by the mean discrepancy across state tokens separates overall write strength from its token-wise allocation. The scale \(r^F\) sets the mean write rate before clipping, while individual discrepancies determine how this rate is distributed across tokens. Clipping bounds the resulting rates. Unlike temporal annealing, the fast state's nominal write rate does not decrease with sequence length.

\subsection{Gated Pose Fusion and Reconstruction}
\label{sec:pose_fusion}

The fast state provides local camera motion, while the slow state provides a long-term pose reference. We propagate the previous fused pose $T_{t-1}$ using the fast branch's relative motion:
\begin{equation}
    \widehat{T}_t^F =
    T_{t-1}(T_{t-1}^F)^{-1}T_t^F,
    \label{eq:pose_propagation}
\end{equation}
where $T_t^F$ denotes the fast-branch camera-to-world pose.

To limit accumulated drift, we partially correct the propagated pose toward the slow prediction $T_t^S$. When their rotational disagreement exceeds a threshold, we reject the correction and retain the propagated pose. This prevents a strongly disagreeing slow orientation from disrupting local tracking. The first fused pose is initialized from the slow branch.

The final reconstruction uses the slow branch's camera-frame pointmaps, transformed into world coordinates using the fused poses. Thus, the fast state improves camera placement without replacing the slow state's predicted geometry. The two memories remain independent, and fusion operates only on their pose predictions.

We provide the complete inference algorithm, exact fast-state update and pose-fusion rules, calibration details, and parameter values in supplementary materials.

%% file: sections/tables_main/rate_analysis/horizon_rate_v2.tex
\begin{table}[!htbp]
  \centering
    \vspace{-10pt}
  \caption{\textbf{Preferred constant write rates across horizons.}
  Best tested rates at the shortest and longest horizons.
  Slopes fit $\log\hat r(T)$ against $\log T$;
  brackets show bootstrap 95\% CIs.}
  \label{tab:write_rate_horizon}
  \scriptsize
  \setlength{\tabcolsep}{1.2pt}
  \resizebox{\columnwidth}{!}{%
  \begin{tabular}{@{}lc
    S[table-format=1.3]@{\,$\to$\,}S[table-format=1.3]
    S[table-format=-1.2]@{\, [}S[table-format=-1.2]@{,\,}S[table-format=-1.2]@{]}@{}}
    \toprule
    Dataset (stride) & Horizon $T$ &
    \multicolumn{2}{c}{Preferred rate $\downarrow$} &
    \multicolumn{3}{c}{Slope [95\% CI]} \\
    \midrule
    ScanNet train (1) & 100--3000 &
    {\bfseries 0.075} & {\bfseries 0.020} & -0.39 & -0.49 & -0.19 \\
    ScanNet train (3) & 100--1500 &
    {\bfseries 0.200} & {\bfseries 0.075} & -0.48 & -0.86 & -0.05 \\
    TUM-dyn (1) & 100--500 &
    {\bfseries 0.075} & {\bfseries 0.030} & -0.66 & -1.21 & -0.01 \\
    7-Scenes (1) & 100--1000 &
    {\bfseries 0.050} & {\bfseries 0.020} & -0.37 & -1.06 & 0.05 \\
    Bonn (1) & 100--800 &
    0.030 & 0.030 & -0.15 & -0.44 & 0.21 \\
    \bottomrule
  \end{tabular}}
  \vspace{-16pt}
\end{table}

%% file: sections/tables_main/rate_analysis/schedule_shapes_v2.tex
\begin{table}[!htbp]
  \centering
  \caption{\textbf{Fixed versus decreasing write rates.}
  ATE relative to CUT3R ($\downarrow$) at short and long horizons at stride 1. Annealing: our annealing write-rate schedule  defined in Eq.~\eqref{eq:decay_schedule}. Parentheses indicate sequence counts. Bold: best; underline: second best.}
  \label{tab:write_rate_schedules}
  \scriptsize
  \setlength{\tabcolsep}{1.4pt}
  \begin{tabular}{@{}lS[table-format=4.0]*{6}{S[table-format=1.3]}@{}}
    \toprule
    Dataset & {$T$} & {Const. 0.10} & {Const. 0.04} & {Linear} & {Step} & {Exp.} & {Annealing} \\
    \midrule
    ScanNet++ (16)    & 100 & {\underline{0.546}} & 0.594 & 0.550 & 0.562 & 0.552 & {\bfseries 0.538} \\
                      & 4500 & 0.485 & 0.260 & 0.244 & {\underline{0.240}} & 0.255 & {\bfseries 0.216} \\
    \midrule
    TUM static (16)   & 100 & {\bfseries 0.533} & 0.551 & 0.545 & 0.547 & {\underline{0.544}} & {\underline{0.544}} \\
                      & 1500 & 0.357 & {\underline{0.188}} & 0.220 & 0.216 & 0.203 & {\bfseries 0.182} \\
    \midrule
    ARKitScenes (45)  & 100 & {\bfseries 0.583} & 0.634 & 0.616 & 0.626 & 0.611 & {\underline{0.592}} \\
                      & 3000 & 0.586 & 0.352 & 0.339 & {\underline{0.332}} & 0.335 & {\bfseries 0.325} \\
    \bottomrule
  \end{tabular}
  \vspace{-10pt}
\end{table}

%% file: sections/tables_main/write_level_vs_token_split_v2.tex
\begin{table}[H]
  \vspace{-8pt}
  \centering
  \captionsetup{skip=2pt}
  \caption{\textbf{Write strength vs. token allocation.}
ATE ratio $\downarrow$ between each modified gate and its original configuration, averaged over six stream sets from ScanNet, 7-Scenes, TUM-dyn, Bonn, and ScanNet++.
Write level is either native or $\rdecay(t)$; token allocation is either native or uniform.}
  \label{tab:write_level_allocation}
  \scriptsize
  \setlength{\tabcolsep}{4pt}
  \renewcommand{\arraystretch}{0.9}
  \begin{tabular}{@{}lccc@{}}
    \toprule
    & Original level & \multicolumn{2}{c}{Annealed level} \\
    \cmidrule(lr){2-2}\cmidrule(l){3-4}
    Gate & Uniform tokens & Original tokens & Uniform tokens \\
    \midrule
    TTT3R   & 0.996 & 0.409 & \textbf{0.385} \\
    FILT3R  & 1.042 & \textbf{0.617} & 0.646 \\
    ReCal3R & 0.977 & \textbf{0.751} & 0.755 \\
    TTSA3R  & 1.011 & 0.450 & \textbf{0.441} \\
    \midrule
    Avg.    & 1.006 & 0.540 & \textbf{0.537} \\
    \bottomrule
  \end{tabular}
  \vspace{-8pt}
\end{table}

%% file: sections/results/results_v4.tex
\section{Results}
\label{sec:results}
\begin{figure*}[t]\centering
\includegraphics[width=\textwidth]{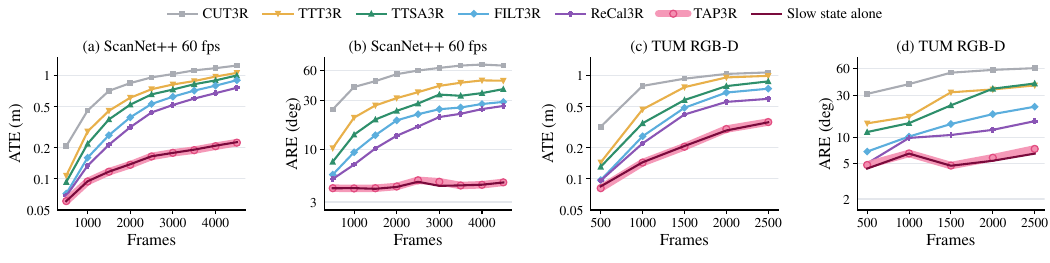}
\caption{\textbf{ATE and absolute rotation error against stream length.} \textbf{(a, b)} ScanNet++ at 60\,fps. At each length $T$, every stream with at least $T$ frames is cut to its first $T$ frames, which are aligned by Sim(3) and scored; streams whose ground truth jumps within those frames are left out. \textbf{(c, d)} The 10 static TUM RGB-D sequences with at least 2,500 frames and ground truth on at least half of their frames, the same sequences at every length. ATE and ARE are means over streams. 
}\label{fig:spp60_ate}\label{fig:spp60_absori}
\end{figure*}

We evaluate \ours{} on camera pose estimation, long-horizon trajectory accuracy, and 3D reconstruction, as well as the compatibility of its annealing schedule with existing adaptive gates methods, including CUT3R \cite{wang2025cut3r}, TTT3R \cite{chen2025ttt3r}, FILT3R \cite{jin2026filt3r}, ReCal3R \cite{li2026recal3r}, and TTSA3R \cite{zheng2026ttsa3r}. We also report the slow state alone as an ablation. It runs CUT3R with the scheduled write rate $\rdecay(t)$ alone. Unless otherwise specified, \ours{} uses hyperparameters calibrated on ScanNet \cite{dai2017scannet} training sequences and fixed across evaluations. We additionally test how far the hyperparameters carry to six out-of-distribution datasets and re-calibrate them on a few scenes of each in supplementary material.

\subsection{Datasets and evaluation protocol}

We evaluate camera pose estimation on ScanNet, the dynamic sequences of TUM RGB-D \cite{sturm2012benchmark}, 7-Scenes \cite{shotton2013scene}, and Bonn \cite{palazzolo2019refusion}, and long-horizon performance on held-out ScanNet++ \cite{yeshwanth2023scannetpp} streams of up to 4,500 frames at 60\,fps and on static TUM RGB-D sequences of up to 2,500 frames at 30\,fps. We refer to the dynamic sequences of TUM RGB-D as TUM-dyn. We additionally evaluate relative pose accuracy on Sintel \cite{butler2012sintel} and KITTI \cite{geiger2012kitti}, 3D reconstruction on 7-Scenes and NRGBD \cite{azinovic2022nrgbd}, and metric depth estimation on Sintel and Bonn. We report absolute trajectory error (ATE), absolute rotation error (ARE), and relative pose error (RPE), alongside reconstruction accuracy, completeness, normal consistency, and metric depth errors. Further evaluation details are provided in the supplementary materials.

\subsection{Camera pose}

We evaluate global pose accuracy with ATE and ARE and local motion accuracy with RPE to examine the trade-off between preserving accumulated geometry and tracking frame-to-frame motion.

\input{sections/tables_main/P1a_v3}

We find that \ours{} achieves lower ATE and ARE than all compared external baselines on the four indoor datasets, as reported in Table~\ref{tab:P1a}. Its average ATE is 0.0955\,m, 22\% lower than 0.122\,m from ReCal3R. Most of the global accuracy improvement comes from the slow state. Adding the fast state improves local tracking, reducing average rotational RPE from 1.811$^\circ$ to 0.850$^\circ$ as in Table~\ref{tab:P1r}.
We observed the largest reductions, $1.588^\circ$ to $0.453^\circ$ from TUM-dyn, and $5.978^\circ$ to $1.609^\circ$ from KITTI.

We show two cases where the slow state makes large rotation errors in Fig.~\ref{fig:twostate_case}. Its predicted camera is rotated $133^\circ$ in (a) and $124^\circ$ in (b) away from ground truth, misplacing the geometry of these frames. With \ours{}, both errors are below $10^\circ$, and the geometry remains aligned.

\input{sections/tables_main/P1r_v2}   %

\subsection{Long-horizon trajectory accuracy}
\begin{figure*}[t]
  \centering
  \includegraphics[width=\textwidth]{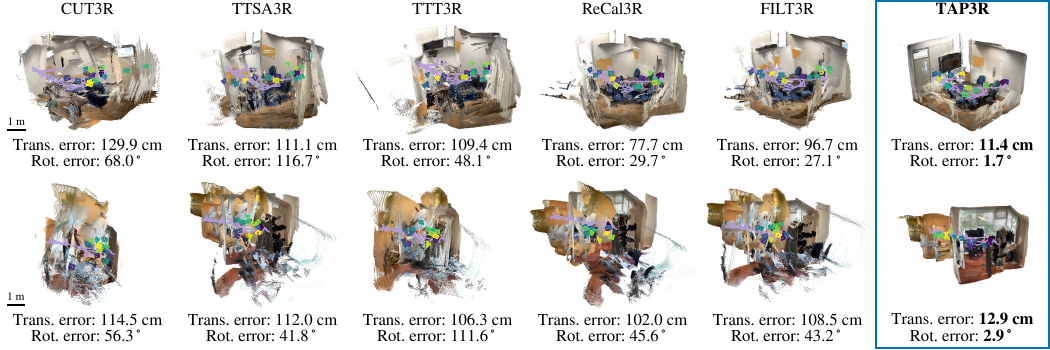}
  \caption[{Reconstruction of two ScanNet++ streams}]{\textbf{Reconstruction of two ScanNet++ streams at 60\,fps.} Each method's own point maps, its predicted cameras, and the ground-truth camera path in light purple, seen from the same viewpoint and at the same scale within each row. Below each panel we show translation error in ATE and rotation error in ARE of the predicted cameras.}
    \label{fig:recon3d}
\end{figure*}

We evaluate \ours{} over increasing sequence horizons on held-out ScanNet++ at 60\,fps and static TUM RGB-D at 30\,fps in Fig.~\ref{fig:spp60_ate}.

On both datasets, \ours{} has lower ATE and ARE than every compared baseline at every evaluated length.
The advantage of TAP3R grows as sequence length increases as reported in Fig.~\ref{fig:spp60_ate}. On ScanNet++ at 60\,fps, \ours{} reaches 0.0945\,m ATE at 1,000 frames, or 71\% of ReCal3R's 0.134\,m. At 4,500 frames, this ratio drops to 29\%, with 0.225\,m for \ours{} and 0.767\,m for ReCal3R. Thus, at the longest horizon, TAP3R reduces ATE by 71\% relative to the strongest compared baseline. Its ARE remains between 4.1$^\circ$ and 4.9$^\circ$ across evaluated horizons, while baseline errors reach 27$^\circ$ and 67$^\circ$. A similar pattern of slower error growth is observed on static TUM RGB-D sequences. These results suggest that temporal write-rate annealing becomes increasingly beneficial as observations accumulate, limiting long-horizon trajectory drift while maintaining stable orientation estimates.

\subsection{3D reconstruction}
\input{sections/tables_main/R7_v2}

We evaluate 3D reconstruction on 7-Scenes and NRGBD using every second frame over the full sequences in Table~\ref{tab:R7}. We transform each method's predicted camera-frame point maps into world coordinates using its estimated camera poses, so pose errors affect the resulting reconstruction. For \ours{}, we use the slow state's point maps and the fused poses. 

We measure reconstruction accuracy (Acc) as the mean nearest-neighbor distance from predicted points to ground truth, and completeness (Comp) in the reverse direction. Normal consistency (NC) measures the mean absolute cosine similarity of corresponding normals, averaged over both directions.

We find that \ours{} achieves the lowest completeness error on both 7-Scenes and NRGBD at 0.0198\,m and 0.0253\,m respectively. Its accuracy error is also lower than every baseline, reaching 0.0197\,m versus 0.0216\,m for ReCal3R on 7-Scenes, and 0.0813\,m versus 0.0923\,m on NRGBD.

We also compare \ours{} with the slow state alone. Their accuracy errors are close: 0.0197 versus 0.0191\,m on 7-Scenes, and 0.0813 versus 0.0797\,m on NRGBD. Normal consistency is also similar. Thus, adding pose fusion largely preserves the reconstruction quality of the slow state.

\input{sections/tables_main/PLP_v2}

Figure~\ref{fig:recon3d} shows the first 4,500 frames of two ScanNet++ streams at 60\,fps, one per row. Every method's reconstruction is built from the camera-frame point maps of every fifth frame, placed with its own predicted poses. Each reconstruction is placed by matching its first camera to the first ground-truth camera, without rescaling, so it keeps the size the method predicts. All panels are drawn from the same virtual camera, looking down at each room at 25$^\circ$ from 13\,m away.

\subsection{Write-rate annealing as a plug-in}
\input{sections/tables_main/PLR_v2}
\input{sections/tables_main/D500p_v3}

We also test whether temporal write-rate annealing can improve existing gates. We preserve each gate's token-wise ordering while setting its mean write rate to $\rdecay(t)$ (Sec.~\ref{sec:method}). This requires no additional state. We denote these variants by ``+ Annealing'' in the tables. For CUT3R, this gives the slow state alone.

We first compare CUT3R and four existing gates with and without annealing on camera pose  in Table~\ref{tab:PLP}. Adding annealing lowers ATE in 21 out of 30 comparisons and ARE in 28 of 30. We observe lower ATE for every gate on ScanNet, 7-Scenes, and Bonn.

We then evaluate reconstruction on 7-Scenes, see Table~\ref{tab:PLR}. Annealing improves all 30 comparisons for Acc, Comp, and Chamfer distance. FILT3R with annealing achieves the lowest mean Acc of 0.0187\,m and Chamfer distance of 0.0195\,m.

Finally, we evaluate metric depth on Sintel and 500 frames of Bonn starting at frame 30, see Table~\ref{tab:D500p}. We find that annealing improves 24 of the 30 metric-depth comparisons, including 11 of 15 on Sintel and 13 of 15 on Bonn.

\subsection{Computing and Memory Cost}

We measure the runtime and memory cost of \ours{} on ten 500-frame streams using a single NVIDIA L40. \ours{} runs at 13.7\,fps, compared with 17.6\,fps for CUT3R and 16.3\,fps for TTT3R. Compared with CUT3R, we incur 28.1\% higher per-frame latency, but peak GPU memory remains nearly unchanged at 3.58GB. Relative to TTT3R, latency increases by 19.1\%, while peak memory drops by 42.5\%.

%% file: sections/tables_main/P1a_v3.tex
\begin{table}[!t]
  \vspace{-6pt}
  \centering
  \caption{\textbf{Camera pose estimation.}
  ATE (m) and ARE ($^\circ$) on four datasets. The last column reports
the geometric mean across datasets.}
  \label{tab:P1a}
  \footnotesize
  \setlength{\tabcolsep}{1.5pt}
  \renewcommand{\arraystretch}{0.88}
  \begin{tabular}{@{}l
    S[table-format=2.3]
    S[table-format=2.4]
    S[table-format=2.4]
    S[table-format=2.4]
    S[table-format=2.4]@{}}
    \toprule
    Method & {ScanNet} & {TUM-dyn} & {7-Scenes} & {Bonn} & {Avg.} \\
    \midrule
    \multicolumn{6}{@{}l}{\textit{ATE (m) $\downarrow$}} \\
    CUT3R      & 0.734 & 0.177 & 0.623 & 0.347 & 0.409 \\
    TTT3R      & 0.431 & 0.110 & 0.431 & 0.283 & 0.276 \\
    FILT3R     & 0.269 & 0.0655 & 0.184 & 0.139 & 0.146 \\
    ReCal3R    & 0.217 & {\underline{0.0639}} & 0.145 & 0.111 & 0.122 \\
    TTSA3R     & 0.357 & 0.0943 & 0.324 & 0.214 & 0.220 \\
    \midrule
    Slow state alone & {\bfseries 0.162} & 0.0792 &
      {\bfseries 0.0975} & {\bfseries 0.0952} & {\underline{0.104}} \\
    \ours{} & {\underline{0.167}} & {\bfseries 0.0514} &
      {\underline{0.0985}} & {\underline{0.0982}} & {\bfseries 0.0955} \\
    \midrule
    \multicolumn{6}{@{}l}{\textit{ARE ($^\circ$) $\downarrow$}} \\
    CUT3R      & 46.7 & 13.4 & 29.87 & 32.91 & 28.01 \\
    TTT3R      & 21.03 & 6.62  & 16.88 & 13.07 & 13.24 \\
    FILT3R     & 10.5 & 4.43  & 5.22  & 5.59  & 6.07 \\
    ReCal3R    & 8.26  & 3.33  & 4.23  & 4.81  & 4.86 \\
    TTSA3R     & 14.88 & 5.01  & 10.27 & 7.75  & 8.78 \\
    \midrule
    Slow state alone & {\bfseries 5.08} & {\underline{2.25}} &
      {\bfseries 2.96} & {\bfseries 4.39} & {\underline{3.49}} \\
    \ours{} & {\underline{5.42}} & {\bfseries 1.77} &
      {\underline{3.04}} & {\underline{4.47}} & {\bfseries 3.38} \\
    \bottomrule
  \end{tabular}
  \vspace{-6pt}
\end{table}

%% file: sections/tables_main/P1r_v2.tex
\begin{table}[!tb]
  \centering
  \caption[{Relative pose error of \ours{}}]{\textbf{Relative pose error of \ours{}.} RPE of the slow state alone and \ours{} on ScanNet, TUM-dyn, Sintel, and KITTI.}
  \label{tab:P1r}
  \footnotesize
  \renewcommand{\arraystretch}{0.88}
  \setlength{\tabcolsep}{1.2pt}
  \begin{tabular}{@{}l
    S[table-format=1.3]S[table-format=1.3]|
    S[table-format=1.3]S[table-format=1.3]@{}}
    \toprule
     & \multicolumn{2}{c|}{\textbf{RPE trans (m) $\downarrow$}}
     & \multicolumn{2}{c}{\textbf{RPE rot (deg) $\downarrow$}} \\
    \cmidrule(lr){2-3} \cmidrule(lr){4-5}
    \textbf{Dataset} & {Slow state alone} & {\ours{}}
      & {Slow state alone} & {\ours{}} \\
    \midrule
    ScanNet & 0.024 & {\bfseries 0.019} & 0.946 & {\bfseries 0.708} \\
    TUM-dyn & 0.019 & {\bfseries 0.011} & 1.588 & {\bfseries 0.453} \\
    Sintel & 0.267 & {\bfseries 0.200} & 1.197 & {\bfseries 1.010} \\
    KITTI & 5.077 & {\bfseries 3.615} & 5.978 & {\bfseries 1.609} \\
    \midrule
    Avg. & 0.157 & {\bfseries 0.112} & 1.811 & {\bfseries 0.850} \\
    \bottomrule
  \end{tabular}

\end{table}

%% file: sections/tables_main/R7_v2.tex
\begin{table}[!b]
\centering
\vspace{-8pt}
\caption[{3D reconstruction}]{\textbf{3D reconstruction.} Acc, Comp, and NC on 7-Scenes and NRGBD. The point maps are placed with each method's own poses.}
\label{tab:R7}
\adjustbox{max width=\columnwidth}{%
\scriptsize
\renewcommand{\arraystretch}{0.95}
\setlength{\tabcolsep}{2.5pt}
\begin{tabular}{@{}l
  S[table-format=1.4]S[table-format=1.4]S[table-format=1.3]|
  S[table-format=1.4]S[table-format=1.4]S[table-format=1.3]@{}}
\toprule
 & \multicolumn{3}{c|}{\textbf{7-Scenes}} & \multicolumn{3}{c}{\textbf{NRGBD}} \\
\cmidrule(lr){2-4} \cmidrule(lr){5-7}
\textbf{Method} & {Acc $\downarrow$} & {Comp $\downarrow$} & {NC $\uparrow$}
 & {Acc $\downarrow$} & {Comp $\downarrow$} & {NC $\uparrow$} \\
\midrule
\multicolumn{7}{l}{\textit{Baselines}} \\
CUT3R & 0.1840 & 0.0852 & 0.533 & 0.3530 & 0.1610 & 0.555 \\
TTT3R & 0.0592 & 0.0275 & 0.554 & 0.1780 & 0.0857 & 0.586 \\
FILT3R & 0.0240 & 0.0226 & {\bfseries 0.560} & 0.1020 & 0.0358 & 0.611 \\
ReCal3R & 0.0216 & 0.0215 & {\bfseries 0.560} & 0.0923 & 0.0320 & \underline{0.615} \\
TTSA3R & 0.0414 & 0.0240 & \underline{0.559} & 0.1470 & 0.0615 & 0.603 \\
\midrule
\multicolumn{7}{l}{\textit{Ours}} \\
Slow state alone & {\bfseries 0.0191} & \underline{0.0207} & {\bfseries 0.560}
 & {\bfseries 0.0797} & \underline{0.0260} & {\bfseries 0.616} \\
\ours{} & \underline{0.0197} & {\bfseries 0.0198} & \underline{0.559}
 & \underline{0.0813} & {\bfseries 0.0253} & 0.611 \\
\bottomrule
\end{tabular}}
\end{table}

%% file: sections/tables_main/PLP_v2.tex
\begin{table*}[t]
\centering
\caption[{Write-rate annealing as a plug-in: camera pose}]{\textbf{Write-rate annealing as a plug-in: camera pose.} ATE and ARE of each gate without and with annealing.}
\label{tab:PLP}
\adjustbox{max width=\textwidth}{%
\scriptsize
\renewcommand{\arraystretch}{0.95}
\setlength{\tabcolsep}{4pt}
\begin{tabular}{@{}l
S[table-format=1.3]S[table-format=2.2]|
S[table-format=1.4]S[table-format=2.2]|
S[table-format=1.3]S[table-format=2.2]|
S[table-format=1.4]S[table-format=2.2]|
S[table-format=1.4]S[table-format=2.2]|
S[table-format=3.1]S[table-format=2.2]@{}}
\toprule
 & \multicolumn{2}{c|}{\textbf{ScanNet}}
 & \multicolumn{2}{c|}{\textbf{TUM-dyn}}
 & \multicolumn{2}{c|}{\textbf{Sintel}}
 & \multicolumn{2}{c|}{\textbf{7-Scenes}}
 & \multicolumn{2}{c|}{\textbf{Bonn}}
 & \multicolumn{2}{c}{\textbf{KITTI}} \\
\cmidrule(lr){2-3} \cmidrule(lr){4-5} \cmidrule(lr){6-7}
\cmidrule(lr){8-9} \cmidrule(lr){10-11} \cmidrule(lr){12-13}
\textbf{Method}
 & {ATE $\downarrow$} & {ARE $\downarrow$}
 & {ATE $\downarrow$} & {ARE $\downarrow$}
 & {ATE $\downarrow$} & {ARE $\downarrow$}
 & {ATE $\downarrow$} & {ARE $\downarrow$}
 & {ATE $\downarrow$} & {ARE $\downarrow$}
 & {ATE $\downarrow$} & {ARE $\downarrow$} \\
\midrule
CUT3R & 0.734 & 46.71 & 0.1770 & 13.40 & 0.715 & 8.53 & 0.6230 & 29.87 & 0.3470 & 32.91 & 165.1 & 52.10 \\
Slow state alone & {\bfseries 0.162} & {\bfseries 5.08} & {\bfseries 0.0792} & {\bfseries 2.25} & {\bfseries 0.621} & {\bfseries 6.95} & {\bfseries 0.0975} & {\bfseries 2.96} & {\bfseries 0.0952} & {\bfseries 4.39} & {\bfseries 157.1} & {\bfseries 30.90} \\
\midrule
TTT3R & 0.431 & 21.03 & 0.1100 & 6.62 & {\bfseries 0.409} & 7.68 & 0.4310 & 16.88 & 0.2830 & 13.07 & {\bfseries 139.3} & 39.20 \\
+ Annealing & {\bfseries 0.188} & {\bfseries 5.41} & {\bfseries 0.0854} & {\bfseries 2.10} & 0.609 & {\bfseries 6.39} & {\bfseries 0.1100} & {\bfseries 3.72} & {\bfseries 0.1230} & {\bfseries 5.92} & 147.7 & {\bfseries 27.60} \\
\midrule
FILT3R & 0.269 & 10.50 & {\bfseries 0.0655} & 4.43 & {\bfseries 0.577} & {\bfseries 6.41} & 0.1840 & 5.22 & 0.1390 & 5.59 & {\bfseries 133.0} & 33.80 \\
+ Annealing & {\bfseries 0.151} & {\bfseries 4.70} & 0.0800 & {\bfseries 2.26} & 0.663 & 6.85 & {\bfseries 0.0960} & {\bfseries 2.99} & {\bfseries 0.0927} & {\bfseries 3.75} & 153.1 & {\bfseries 24.20} \\
\midrule
ReCal3R & 0.217 & 8.26 & {\bfseries 0.0639} & 3.33 & 0.786 & {\bfseries 6.53} & 0.1450 & 4.23 & 0.1110 & 4.81 & {\bfseries 132.7} & 33.90 \\
+ Annealing & {\bfseries 0.162} & {\bfseries 5.30} & 0.0778 & {\bfseries 2.11} & {\bfseries 0.637} & 6.97 & {\bfseries 0.0954} & {\bfseries 2.98} & {\bfseries 0.0962} & {\bfseries 4.59} & 152.1 & {\bfseries 29.30} \\
\midrule
TTSA3R & 0.357 & 14.88 & 0.0943 & 5.01 & {\bfseries 0.569} & 7.51 & 0.3240 & 10.27 & 0.2140 & 7.75 & {\bfseries 126.8} & 34.20 \\
+ Annealing & {\bfseries 0.173} & {\bfseries 4.96} & {\bfseries 0.0855} & {\bfseries 2.08} & 0.693 & {\bfseries 6.44} & {\bfseries 0.1050} & {\bfseries 3.27} & {\bfseries 0.1060} & {\bfseries 4.34} & 142.1 & {\bfseries 24.10} \\
\bottomrule
\end{tabular}}
\vspace{10pt}
\end{table*}

%% file: sections/tables_main/PLR_v2.tex
\begin{table}[!tb]
\centering
\caption[{Write-rate annealing as a plug-in: reconstruction}]{\textbf{Write-rate annealing as a plug-in: reconstruction.} Reconstruction on 7-Scenes of each gate without and with annealing.}
\label{tab:PLR}
\resizebox{\columnwidth}{!}{%
\footnotesize
\renewcommand{\arraystretch}{0.95}
\setlength{\tabcolsep}{1.5pt}
\begin{tabular}{@{}l
S[table-format=1.4]S[table-format=1.5]
S[table-format=1.4]S[table-format=1.5]
S[table-format=1.3]
S[table-format=1.4]S[table-format=1.5]@{}}
\toprule
 & \multicolumn{2}{c}{Acc $\downarrow$}
 & \multicolumn{2}{c}{Comp $\downarrow$}
 & {NC $\uparrow$}
 & \multicolumn{2}{c}{Chamfer $\downarrow$} \\
\cmidrule(lr){2-3} \cmidrule(lr){4-5} \cmidrule(lr){7-8}
\textbf{Method} & {Mean} & {Med.} & {Mean} & {Med.} & {Mean} & {Mean} & {Med.} \\
\midrule
CUT3R & 0.1840 & 0.12900 & 0.0852 & 0.02830 & 0.533 & 0.1350 & 0.07850 \\
Slow state alone & {\bfseries 0.0191} & {\bfseries 0.00813} & {\bfseries 0.0207} & {\bfseries 0.00313} & {\bfseries 0.560} & {\bfseries 0.0199} & {\bfseries 0.00563} \\
\midrule
TTT3R & 0.0592 & 0.03330 & 0.0275 & 0.00493 & 0.554 & 0.0433 & 0.01910 \\
+ Annealing & {\bfseries 0.0293} & {\bfseries 0.01370} & {\bfseries 0.0221} & {\bfseries 0.00312} & {\bfseries 0.557} & {\bfseries 0.0257} & {\bfseries 0.00839} \\
\midrule
FILT3R & 0.0240 & 0.01110 & 0.0226 & 0.00365 & {\bfseries 0.560} & 0.0233 & 0.00735 \\
+ Annealing & {\bfseries 0.0187} & {\bfseries 0.00784} & {\bfseries 0.0204} & {\bfseries 0.00296} & 0.559 & {\bfseries 0.0195} & {\bfseries 0.00540} \\
\midrule
ReCal3R & 0.0216 & 0.00968 & 0.0215 & 0.00362 & {\bfseries 0.560} & 0.0216 & 0.00665 \\
+ Annealing & {\bfseries 0.0195} & {\bfseries 0.00862} & {\bfseries 0.0207} & {\bfseries 0.00353} & 0.559 & {\bfseries 0.0201} & {\bfseries 0.00607} \\
\midrule
TTSA3R & 0.0414 & 0.02110 & 0.0240 & 0.00393 & {\bfseries 0.559} & 0.0327 & 0.01250 \\
+ Annealing & {\bfseries 0.0240} & {\bfseries 0.01070} & {\bfseries 0.0204} & {\bfseries 0.00312} & 0.559 & {\bfseries 0.0222} & {\bfseries 0.00689} \\
\bottomrule
\end{tabular}}
\vspace{10pt}
\end{table}

%% file: sections/tables_main/D500p_v3.tex
\begin{table}[t]
  \centering
  \caption{\textbf{Write-rate annealing as a plug-in for metric depth.}
  Results on Sintel and Bonn RGB-D Dynamic, without scale alignment. AbsRel is mean absolute
  relative depth error $\downarrow$; $\delta$ is the percentage of
  predicted depths within a factor of $1.25$ of ground truth
  $\uparrow$; log is RMSE in log-depth $\downarrow$. 
  }
  \label{tab:D500p}
  \scriptsize
  \setlength{\tabcolsep}{1.4pt}
  \renewcommand{\arraystretch}{1.08}
  \begin{tabular}{@{}l
    S[table-format=1.3]S[table-format=2.1]S[table-format=1.3]
    @{\hspace{4pt}}S[table-format=1.3]S[table-format=2.1]S[table-format=1.3]@{}}
    \toprule
    & \multicolumn{3}{c}{Sintel} & \multicolumn{3}{c}{Bonn} \\
    \cmidrule(lr){2-4}\cmidrule(l){5-7}
    Method & {AbsRel$\downarrow$} & {$\delta\uparrow$} & {log$\downarrow$}
           & {AbsRel$\downarrow$} & {$\delta\uparrow$} & {log$\downarrow$} \\
    \midrule
    CUT3R & 1.021 & 23.7 & 0.861 & 0.099 & 90.7 & 0.154 \\
    Slow state alone & {\bfseries 0.930} & {\bfseries 25.2} & {\bfseries 0.826}
                     & {\bfseries 0.094} & {\bfseries 93.5} & {\bfseries 0.151} \\
    \midrule
    TTT3R & 0.978 & 23.3 & 0.838 & 0.099 & 92.2 & 0.154 \\
    \quad+ Annealing & {\bfseries 0.948} & {\bfseries 24.2} & {\bfseries 0.830}
                 & {\bfseries 0.095} & {\bfseries 93.9} & {\bfseries 0.152} \\
    \addlinespace[1.5pt]
    FILT3R & 0.932 & {\bfseries 25.2} & {\bfseries 0.824}
           & {\bfseries 0.090} & {\bfseries 94.3} & 0.150 \\
    \quad+ Annealing & {\bfseries 0.931} & 25.0 & 0.826
                 & 0.092 & 94.0 & {\bfseries 0.149} \\
    \addlinespace[1.5pt]
    ReCal3R & {\bfseries 0.924} & {\bfseries 25.4} & 0.826
            & 0.096 & 93.1 & 0.153 \\
    \quad+ Annealing & 0.929 & 25.2 & {\bfseries 0.826}
                 & {\bfseries 0.094} & {\bfseries 93.5} & {\bfseries 0.152} \\
    \addlinespace[1.5pt]
    TTSA3R & 0.961 & 24.7 & 0.831 & 0.097 & 93.1 & 0.154 \\
    \quad+ Annealing & {\bfseries 0.933} & {\bfseries 24.9} & {\bfseries 0.826}
                 & {\bfseries 0.093} & {\bfseries 93.8} & {\bfseries 0.150} \\
    \bottomrule
  \end{tabular}
  \vspace{10pt}
\end{table}

%% file: sections/conclusion_v2.tex
\section{Conclusion}
\label{sec:conclusion}
We introduced \ours{}, a training-free method for long-horizon streaming 3D reconstruction. Our analysis shows that preferred memory write rates decrease with sequence horizon, and that overall write strength matters more than its allocation across tokens on long indoor streams. Building on these findings, \ours{} combines the annealing schedule that preserves geometric context with an adaptive fast state for local tracking. On held-out ScanNet++, it substantially reduces long-horizon trajectory drift, while the fast state improves rotational accuracy without sacrificing global pose accuracy. The annealing schedule also extends to existing token-adaptive gates without retraining.

%% file: supplementary.tex
\onecolumn
\appendix
\renewcommand{\thesection}{\Alph{section}}
\renewcommand{\thesubsection}{\thesection.\arabic{subsection}}
\renewcommand{\thesubsubsection}{\thesubsection.\arabic{subsubsection}}
\setcounter{figure}{0}
\setcounter{table}{0}
\setcounter{equation}{0}
\setcounter{algorithm}{0}
\renewcommand{\thefigure}{S\arabic{figure}}
\renewcommand{\thetable}{S\arabic{table}}
\renewcommand{\theequation}{S\arabic{equation}}
\renewcommand{\thealgorithm}{S\arabic{algorithm}}
\renewcommand{\theHsection}{supp.\Alph{section}}
\renewcommand{\theHfigure}{supp.\arabic{figure}}
\renewcommand{\theHtable}{supp.\arabic{table}}
\renewcommand{\theHequation}{supp.\arabic{equation}}
\providecommand{\theHalgorithm}{}
\renewcommand{\theHalgorithm}{supp.\arabic{algorithm}}

\begin{center}
  {\Large\bfseries Supplementary Material\par}
\end{center}
\medskip

\setcounter{bottomnumber}{3}
\setlength{\textfloatsep}{10pt plus 2pt minus 2pt}
\setlength{\floatsep}{8pt plus 2pt minus 2pt}
\setlength{\intextsep}{10pt plus 2pt minus 2pt}
\captionsetup[table]{position=top,font=small,skip=5pt}
\renewcommand{\placetable}[1]{%
  \begin{table}[!htbp]
    \centering
    \captionsetup{width=\linewidth}
    #1\par
    \adjustbox{max width=\linewidth,max totalheight=0.86\textheight}{\usebox\tabbox}
  \end{table}}

\input{sections/supplementary/tex/design_comparison_v4}

\input{sections/supplementary/tex/afg_v1}

\input{sections/supplementary/tex/pose_tracking_analysis_v1}

\input{sections/supplementary/tex/discussion_v3}

\input{sections/supplementary/tex/quants_v1}

\input{sections/supplementary/tex/quals_v1}

\input{sections/supplementary/tex/imple_details_v1}

\FloatBarrier

%% file: sections/supplementary/tex/design_comparison_v4.tex
\section{Design Comparison with Prior Methods}
\label{supp:design}

We compare existing recurrent reconstruction methods along two design dimensions: how much and where to write into memory, and whether local tracking shares the same state as long-term reconstruction. We first compare the memory-update mechanisms of existing baselines and related approaches, then examine alternative designs for tracking and memory.

\paragraph{Horizon-Dependent Write Control.} 
\ours{} explicitly controls the slow state's mean write strength based on the number of processed frames, independently of token allocation. This differs from existing gates in how the overall write strength is determined. CUT3R~\cite{wang2025cut3r} fully replaces its recurrent state, while TTT3R uses cross-attention to assign token-wise write rates~\cite{chen2025ttt3r}. TTSA3R uses temporal state changes and spatial observation consistency to adapt updates~\cite{zheng2026ttsa3r}. FILT3R propagates per-token variance and estimates process noise from temporal drift; its gain can decrease as evidence accumulates~\cite{jin2026filt3r}. ReCal3R uses state deviation and attention entropy to interpolate between a conservative and a candidate rate, and notes that preferred fallback strength depends on horizon~\cite{li2026recal3r}. AFG rescales TTT3R's token gate using frame-level changes in image or pose features~\cite{ren2026stateupdate}. 
These methods determine updates using different signals. \ours{} can preserve their token ordering while imposing its horizon-dependent mean write strength. We examine AFG's low write strength and its interaction with \ours{} in Sec.~\ref{supp:disc_afg}.

\paragraph{Decreasing Writes for Long-Term Accuracy.} 
A high fixed write rate can lead to long-horizon drift, while a low rate can sacrifice short-horizon accuracy. Finding~2 shows that decreasing schedules outperform the tested high fixed rate on long streams and the low fixed rate on short streams (Table~2 of the main paper). Other memory-control methods also limit the influence of new observations, but use different mechanisms.
Kalman filtering adjusts correction gains based on uncertainty~\cite{kalman1960filtering,mehra1970adaptive,haarnoja2016backprop}, while volumetric fusion reduces update strength as observations accumulate~\cite{curless1996volumetric,newcombe2011kinectfusion}.
BAT3R protects consolidated state regions~\cite{li2026bat3r}, while Info3R adjusts frame-wide update rates based on redundancy and informativeness~\cite{baek2026info3r}. These methods offer different ways to limit the influence of new observations on accumulated memory. With decreasing write strength, the remaining challenge is to maintain accurate local tracking.

\paragraph{Separating Local Tracking from Long-Term Memory.} 
Conservative writes preserve long-term memory but can cause occasional large errors in local tracking. \ours{} addresses this by maintaining separate slow and fast states and combining their poses. The evaluated gates instead use one recurrent state for both reconstruction and pose estimation. Mem3R also separates tracking from mapping, and OnlineX separates an active local state from a stable global state; both use dedicated trained memories~\cite{liu2026mem3r,xia2026onlinex}. \ours{} achieves this separation at inference time with a frozen backbone, without retraining. This differs from test-time adaptation of model parameters or visual prompts~\cite{sun2020testtimetraining,yuan2025test3r}. TTT3R interprets recurrent updates as fast-weight learning~\cite{chen2025ttt3r}. Slot3R maintains multiple states at shared spatial addresses, with storage that can grow with the scene~\cite{zhang2026slot3r}. \ours{} instead retains two fixed-size recurrent states and fuses their pose predictions, without expanding stored scene history. The fast state supplies frame-to-frame motion, while the slow state provides the long-term pose reference and scene geometry.

%% file: sections/supplementary/tex/afg_v1.tex
\section{Comparison with AFG}
\label{supp:disc_afg}

AFG~\cite{ren2026stateupdate} controls write rate strength using frame-to-frame feature changes and maintains a single recurrent state. In contrast, \ours{} uses temporal annealing and separates long-term reconstruction from local tracking through two states and pose fusion. We compare their accuracy in Sec.~\ref{supp:extra_baseline}, examine their write-rate behavior in Sec.~\ref{suppl:afg_write_strength}, and test how our two components interact with AFG in Sec.~\ref{suppl:afg_combine}.

\subsection{Benchmark Comparisons}

\label{supp:extra_baseline}

The code of AFG was released shortly before our submission, so we include it in the supplementary comparisons. We use AFG-Pose, referred to as AFG below, rather than AFG-Img. We run the authors' released code with its default gate constants on the same streams and evaluation as the other baselines; as for every method, the state is never reset (the AFG paper resets it every 100 frames on KITTI). We extend the main-paper comparisons to include AFG below.

\emph{Camera pose.} We extend the camera pose comparison from the main paper to include AFG (Table~\ref{tab:afg_pose}). \ours{} has the lowest average ATE and ARE. AFG performs best among the existing baselines and achieves the lowest ATE on TUM-dyn and 7-Scenes.

\begin{figure}[!htbp]
  \centering
  \includegraphics[width=\linewidth]{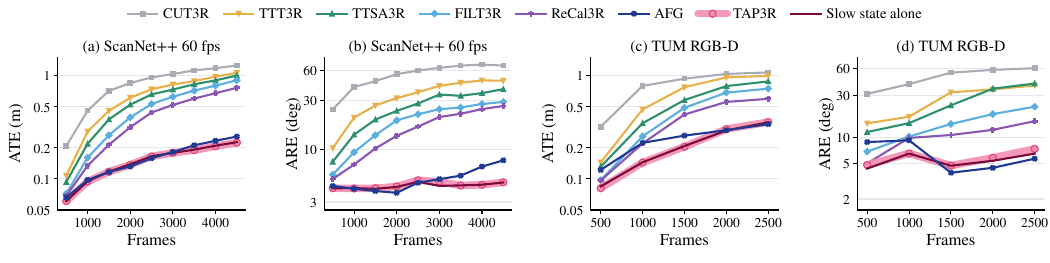}
  \caption{\textbf{ATE and absolute rotation error against stream length, with AFG.}
  Streams and protocol of Fig.~\ref{fig:spp60_ate} of the main paper: \textbf{(a, b)} ScanNet++ at 60\,fps; \textbf{(c, d)} the 10 static TUM RGB-D sequences with at least 2,500 frames.}
  \label{fig:afg_long}
\end{figure}

\emph{Long-horizon trajectory accuracy.}
We include AFG in the long-horizon comparisons of the main paper (Fig.~\ref{fig:afg_long}). Tables~\ref{tab:afg_long_ate} and~\ref{tab:afg_long_are} summarize ATE and ARE averaged over stream lengths. \ours{} has lower average ATE and ARE than AFG on both datasets. On ScanNet++, the two methods have similar ATE up to 3,000 frames, but \ours{} performs better on longer streams in both ATE and ARE. On TUM RGB-D, \ours{} has lower ATE up to 1,500 frames, while AFG has lower ATE at longer horizons.

\emph{3D reconstruction.} We include AFG in the reconstruction comparison of the main paper (Table~\ref{tab:afg_recon}). \ours{} and its slow state achieve the best results on 7-Scenes, while AFG performs best on NRGBD.

\begin{table}[!htbp]
\begin{minipage}[t]{0.46\linewidth}
  \centering
  \captionsetup{width=\linewidth}
  \caption{\textbf{Camera pose estimation.}
  ATE (m) and ARE ($^\circ$) on four datasets. The last column reports the geometric mean across datasets.}
  \label{tab:afg_pose}
  \footnotesize
  \setlength{\tabcolsep}{1.5pt}
  \renewcommand{\arraystretch}{0.92}
  \adjustbox{max width=\linewidth}{%
  \begin{tabular}{@{}l
    S[table-format=2.3]
    S[table-format=2.4]
    S[table-format=2.4]
    S[table-format=2.4]
    S[table-format=2.4]@{}}
    \toprule
    Method & {ScanNet} & {TUM-dyn} & {7-Scenes} & {Bonn} & {Avg.} \\
    \midrule
    \multicolumn{6}{@{}l}{\textit{ATE (m) $\downarrow$}} \\
    CUT3R      & 0.734 & 0.177 & 0.623 & 0.347 & 0.409 \\
    TTT3R      & 0.431 & 0.110 & 0.431 & 0.283 & 0.276 \\
    FILT3R     & 0.269 & 0.0655 & 0.184 & 0.139 & 0.146 \\
    ReCal3R    & 0.217 & 0.0639 & 0.145 & 0.111 & 0.122 \\
    TTSA3R     & 0.357 & 0.0943 & 0.324 & 0.214 & 0.220 \\
    AFG        & 0.195 & {\bfseries 0.0507} & {\bfseries 0.0938} & 0.108 & {\underline{0.100}} \\
    \midrule
    Slow state alone & {\bfseries 0.162} & 0.0792 &
      {\underline{0.0975}} & {\bfseries 0.0952} & 0.104 \\
    \ours{} & {\underline{0.167}} & {\underline{0.0514}} &
      0.0985 & {\underline{0.0982}} & {\bfseries 0.0955} \\
    \midrule
    \multicolumn{6}{@{}l}{\textit{ARE ($^\circ$) $\downarrow$}} \\
    CUT3R      & 46.7 & 13.4 & 29.87 & 32.91 & 28.01 \\
    TTT3R      & 21.03 & 6.62  & 16.88 & 13.07 & 13.24 \\
    FILT3R     & 10.5 & 4.43  & 5.22  & 5.59  & 6.07 \\
    ReCal3R    & 8.26  & 3.33  & 4.23  & 4.81  & 4.86 \\
    TTSA3R     & 14.88 & 5.01  & 10.27 & 7.75  & 8.78 \\
    AFG        & 5.66  & {\underline{2.03}} & {\underline{3.03}} & 6.58 & 3.89 \\
    \midrule
    Slow state alone & {\bfseries 5.08} & 2.25 &
      {\bfseries 2.96} & {\bfseries 4.39} & {\underline{3.49}} \\
    \ours{} & {\underline{5.42}} & {\bfseries 1.77} &
      3.04 & {\underline{4.47}} & {\bfseries 3.38} \\
    \bottomrule
  \end{tabular}}
\end{minipage}\hfill
\begin{minipage}[t]{0.5\linewidth}
  \centering
  \captionsetup{width=\linewidth}
  \caption{\textbf{3D reconstruction.} Acc, Comp, and NC on 7-Scenes and NRGBD. The point maps are placed with each method's own poses.}
  \label{tab:afg_recon}
  \footnotesize
  \renewcommand{\arraystretch}{0.92}
  \setlength{\tabcolsep}{2.5pt}
  \adjustbox{max width=\linewidth}{%
  \begin{tabular}{@{}l
    S[table-format=1.4]S[table-format=1.4]S[table-format=1.3]|
    S[table-format=1.4]S[table-format=1.4]S[table-format=1.3]@{}}
  \toprule
   & \multicolumn{3}{c|}{\textbf{7-Scenes}} & \multicolumn{3}{c}{\textbf{NRGBD}} \\
  \cmidrule(lr){2-4} \cmidrule(lr){5-7}
  \textbf{Method} & {Acc $\downarrow$} & {Comp $\downarrow$} & {NC $\uparrow$}
   & {Acc $\downarrow$} & {Comp $\downarrow$} & {NC $\uparrow$} \\
  \midrule
  \multicolumn{7}{l}{\textit{Baselines}} \\
  CUT3R & 0.1840 & 0.0852 & 0.533 & 0.3530 & 0.1610 & 0.555 \\
  TTT3R & 0.0592 & 0.0275 & 0.554 & 0.1780 & 0.0857 & 0.586 \\
  FILT3R & 0.0240 & 0.0226 & {\bfseries 0.560} & 0.1020 & 0.0358 & 0.611 \\
  ReCal3R & 0.0216 & 0.0215 & {\bfseries 0.560} & 0.0923 & 0.0320 & 0.615 \\
  TTSA3R & 0.0414 & 0.0240 & {\underline{0.559}} & 0.1470 & 0.0615 & 0.603 \\
  AFG & 0.0249 & 0.0208 & 0.558 & {\bfseries 0.0792} & {\bfseries 0.0231} & {\bfseries 0.623} \\
  \midrule
  \multicolumn{7}{l}{\textit{Ours}} \\
  Slow state alone & {\bfseries 0.0191} & {\underline{0.0207}} & {\bfseries 0.560}
   & {\underline{0.0797}} & 0.0260 & {\underline{0.616}} \\
  \ours{} & {\underline{0.0197}} & {\bfseries 0.0198} & {\underline{0.559}}
   & 0.0813 & {\underline{0.0253}} & 0.611 \\
  \bottomrule
  \end{tabular}}
\end{minipage}
\end{table}

\begin{table}[!htbp]
\begin{minipage}[t]{0.48\linewidth}
  \centering
  \captionsetup{width=\linewidth}
  \caption{\textbf{Long-horizon ATE (m) averaged over stream lengths.}
  Mean of each ATE curve of Fig.~\ref{fig:afg_long} over its stream lengths. \emph{All}: the two datasets weighted by their number of streams.}
  \label{tab:afg_long_ate}
  \footnotesize
  \renewcommand{\arraystretch}{0.92}
  \setlength{\tabcolsep}{5pt}
  \begin{tabular}{@{}l
    S[table-format=1.3]S[table-format=1.3]|S[table-format=1.3]@{}}
  \toprule
  \textbf{Method} & {ScanNet++} & {TUM RGB-D} & {All} \\
  \midrule
  CUT3R & 0.870 & 0.837 & 0.864 \\
  TTT3R & 0.665 & 0.672 & 0.666 \\
  FILT3R & 0.499 & 0.458 & 0.491 \\
  ReCal3R & 0.417 & 0.380 & 0.410 \\
  TTSA3R & 0.596 & 0.549 & 0.587 \\
  AFG & 0.162 & 0.250 & 0.178 \\
  \midrule
  Slow state alone & {\underline{0.154}} & {\bfseries 0.218} & {\underline{0.166}} \\
  \ours{} & {\bfseries 0.153} & {\underline{0.219}} & {\bfseries 0.165} \\
  \bottomrule
  \end{tabular}
\end{minipage}\hfill
\begin{minipage}[t]{0.48\linewidth}
  \centering
  \captionsetup{width=\linewidth}
  \caption{\textbf{Long-horizon ARE ($^\circ$) averaged over stream lengths.}
  Mean of each ARE curve of Fig.~\ref{fig:afg_long} over its stream lengths. \emph{All}: the two datasets weighted by their number of streams.}
  \label{tab:afg_long_are}
  \footnotesize
  \renewcommand{\arraystretch}{0.92}
  \setlength{\tabcolsep}{5pt}
  \begin{tabular}{@{}l
    S[table-format=2.2]S[table-format=2.2]|S[table-format=2.2]@{}}
  \toprule
  \textbf{Method} & {ScanNet++} & {TUM RGB-D} & {All} \\
  \midrule
  CUT3R & 54.83 & 48.94 & 53.78 \\
  TTT3R & 34.31 & 27.56 & 33.11 \\
  FILT3R & 19.75 & 14.38 & 18.79 \\
  ReCal3R & 16.35 & 10.60 & 15.32 \\
  TTSA3R & 26.25 & 25.11 & 26.05 \\
  AFG & 5.06 & 6.47 & 5.31 \\
  \midrule
  Slow state alone & {\bfseries 4.34} & {\bfseries 5.54} & {\bfseries 4.56} \\
  \ours{} & {\underline{4.41}} & {\underline{5.90}} & {\underline{4.68}} \\
  \bottomrule
  \end{tabular}
\end{minipage}
\end{table}

\subsection{Write Strength Analysis}
\label{suppl:afg_write_strength}

We now read AFG through the write-strength view of Sec.~\ref{supp:design}. AFG scales the token gate $g_{t,i}$ of TTT3R by one scalar per frame:
\begin{equation}
  r_{t,i}=\alpha_t\,g_{t,i},\qquad
  \alpha_t=\operatorname{sigmoid}\!\left(\kappa\left(\lVert p_t-p_{t-1}\rVert_2-\tau\right)\right),
  \label{eq:afg_gate}
\end{equation}
where $p_t$ is the pose token of the decoder at frame $t$, with $\kappa=3$ and $\tau=1$ in the released setting. A frame whose pose token changes little is barely written.

\begin{figure}[!htbp]
  \centering
  \includegraphics[width=\linewidth]{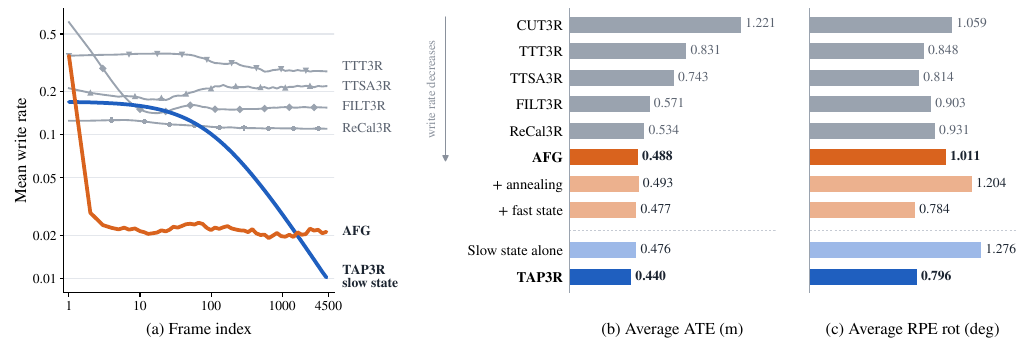}
  \caption{\textbf{Write rate and average pose accuracy.}
  \textbf{(a)} Mean write rate over the frame index on ScanNet++ at 60\,fps (median over streams).
  \textbf{(b)} Average ATE and \textbf{(c)} average rotational RPE on the six standard pose benchmarks (ScanNet, TUM-dyn, Sintel, 7-Scenes, Bonn, KITTI; geometric mean over datasets).
  Existing methods are ordered by decreasing write rate.
  The rows ``+\,annealing'' and ``+\,fast state'' apply one component of \ours{} to AFG. }%
  \label{fig:afg_case}
\end{figure}

We first measure how much AFG writes. After the first few frames, its mean write rate stays near $0.02$ until the end of a stream, the lowest among existing gates (Fig.~\ref{fig:afg_case}a). Eq.~\eqref{eq:afg_gate} has no dependence on the number of processed frames, so AFG acts as a low constant write strength. The slow state of \ours{} starts higher and anneals below this level on long streams.

AFG's results are consistent with our write-strength findings (Sec.~\ref{supp:disc_strength}). Among existing methods, average ATE decreases as the mean write rate falls. AFG writes the least and achieves the lowest ATE, close to our slow state alone (Fig.~\ref{fig:afg_case}a,b). Local tracking shows the opposite trend. Among the gated methods, rotational RPE generally rises as write rate falls, with AFG the highest and our slow state alone even higher. This reveals the cost of using a single state with low write strength for local tracking (Secs.~\ref{supp:design} and~\ref{supp:disc_decoupling}). By tracking local motion in a separate fast state, \ours{} achieves the lowest average ATE and a rotational RPE surpassed only by AFG augmented with our fast state (Fig.~\ref{fig:afg_case}b,c; Table~\ref{tab:P1}).

\subsection{Combining AFG with TAP3R}
\label{suppl:afg_combine}

We first apply our annealing schedule to AFG (Fig.~\ref{fig:afg_case}b,c). AFG scales its token-wise rates using a frame-dependent factor, while our plug-in sets their mean to $\rdecay(t)$. The latter overrides AFG's frame-dependent control of the mean write rate, rather than preserving both mechanisms. This combination does not improve AFG's ATE, and AFG then performs like our slow state alone, since the write level, not the token allocation, sets the accuracy (Sec.~\ref{supp:disc_strength}).

We next keep AFG's original write-rate rule and add our fast state and pose fusion. This reduces its rotational RPE from $1.011^\circ$ to $0.784^\circ$, comparable to \ours{} at $0.796^\circ$, while ATE remains comparable (0.488 vs.\ 0.477\,m). AFG's high rotational RPE is the cost of tracking local motion in a single state that writes little (Sec.~\ref{supp:disc_decoupling}); our fast state reduces this error without changing AFG's update rule.

%% file: sections/supplementary/tex/pose_tracking_analysis_v1.tex
\section{Camera Pose and Tracking Analysis}

We further examine the local tracking accuracy of
TAP3R and the role of its fast state. We first compare
camera pose and relative motion errors across six
datasets in Sec.~\ref{supp:pose6}. We then examine the large
frame-to-frame rotation errors of the slow state
and how TAP3R reduces them in Sec.~\ref{supp:rotfail}.

\subsection{Additional Camera Pose Results}
\label{supp:pose6}
Table~\ref{tab:P1} adds Sintel and KITTI to the camera pose comparison of the main paper and reports the relative pose error. \ours{} has the lowest average ATE and rotational RPE. 
The fast state lowers the rotational RPE of the slow state most on TUM-dyn and KITTI.

\input{sections/supplementary/tables/P1}

\subsection{Local Rotation Errors}
\label{supp:rotfail}
\begin{figure}[!htbp]
  \centering
  \includegraphics[width=0.49\linewidth]{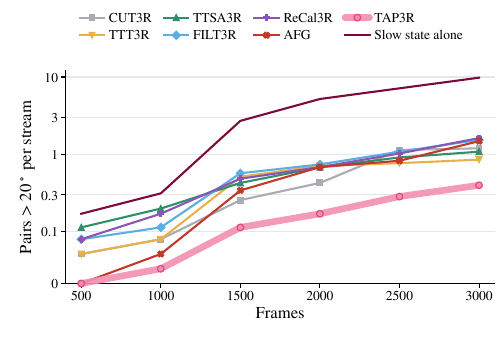}
  \caption{\textbf{Large rotation errors along the stream.} Mean number of adjacent-frame pairs with a rotation error above 20$^\circ$ within the first $t$ frames, per stream, on the 35 held-out ScanNet++ streams at 30\,fps with at least 3,000 frames (stride 1; the pairs and errors of Table~\ref{tab:rotfail}). The vertical axis is logarithmic above 0.1.}
  \label{fig:rotfail_curve}
\end{figure}

Table~\ref{tab:rotfail} examines the rotation error between adjacent frames on held-out ScanNet++ at 30\,fps. The slow state alone keeps the absolute orientation accurate, but a small share of its frame pairs has rotation errors above 20$^\circ$, several times that of the other methods, and this share grows with the stream length (Fig.~\ref{fig:rotfail_curve}). Its median error stays close to that of TTT3R, so these rare failures, rather than a general loss of accuracy, raise its rotational RPE. \ours{} substantially reduces these large errors and achieves the lowest RMSE across all three settings, while retaining the absolute orientation accuracy of its slow state.

\input{sections/supplementary/tables/ROT}

%% file: sections/supplementary/tables/P1.tex
\sbox\tabbox{%
\footnotesize\renewcommand{\arraystretch}{1.05}
\setlength{\tabcolsep}{1.5pt}
\begin{tabular}{@{}lccc<{\hspace{2pt}}|ccc<{\hspace{2pt}}|ccc<{\hspace{2pt}}|ccc<{\hspace{2pt}}||ccc<{\hspace{2pt}}|ccc<{\hspace{2pt}}|ccc<{\hspace{2pt}}@{}}
\toprule
 & \multicolumn{3}{c}{\textbf{ScanNet}} & \multicolumn{3}{c}{\textbf{TUM-dyn}} & \multicolumn{3}{c}{\textbf{7-Scenes}} & \multicolumn{3}{c}{\textbf{Bonn}} & \multicolumn{3}{c}{\textbf{Sintel}} & \multicolumn{3}{c}{\textbf{KITTI}} & \multicolumn{3}{c}{\textbf{Avg.}} \\
\cmidrule(lr){2-4} \cmidrule(lr){5-7} \cmidrule(lr){8-10} \cmidrule(lr){11-13} \cmidrule(lr){14-16} \cmidrule(lr){17-19} \cmidrule(lr){20-22}
\textbf{Method} & ATE $\downarrow$ & \makecell{RPE\\trans $\downarrow$} & \makecell{RPE\\rot $\downarrow$} & ATE $\downarrow$ & \makecell{RPE\\trans $\downarrow$} & \makecell{RPE\\rot $\downarrow$} & ATE $\downarrow$ & \makecell{RPE\\trans $\downarrow$} & \makecell{RPE\\rot $\downarrow$} & ATE $\downarrow$ & \makecell{RPE\\trans $\downarrow$} & \makecell{RPE\\rot $\downarrow$} & ATE $\downarrow$ & \makecell{RPE\\trans $\downarrow$} & \makecell{RPE\\rot $\downarrow$} & ATE $\downarrow$ & \makecell{RPE\\trans $\downarrow$} & \makecell{RPE\\rot $\downarrow$} & ATE $\downarrow$ & \makecell{RPE\\trans $\downarrow$} & \makecell{RPE\\rot $\downarrow$} \\
\midrule
\multicolumn{22}{l}{\textit{Baselines}} \\
CUT3R & 0.734 & 0.0200 & \textbf{0.683} & 0.177 & \textbf{0.0064} & 0.518 & 0.623 & 0.0186 & 0.799 & 0.347 & \textbf{0.0125} & 1.838 & 0.715 & 0.237 & \textbf{0.793} & 165.1 & \textbf{3.257} & 3.420 & 1.221 & \textbf{0.0533} & 1.059 \\
TTT3R & 0.431 & \underline{0.0194} & 0.710 & 0.110 & \underline{0.0094} & 0.456 & 0.431 & 0.0190 & 0.587 & 0.283 & 0.0199 & 1.243 & \textbf{0.409} & \textbf{0.199} & 0.996 & 139.3 & \underline{3.512} & \underline{1.579} & 0.831 & \underline{0.0603} & 0.848 \\
FILT3R & 0.269 & 0.0203 & 0.834 & 0.0655 & 0.0097 & \underline{0.435} & 0.184 & 0.0160 & 0.442 & 0.139 & 0.0198 & \underline{0.967} & 0.577 & 0.283 & 1.220 & 133.0 & 4.279 & 2.870 & 0.571 & 0.0650 & 0.903 \\
ReCal3R & 0.217 & 0.0205 & 0.811 & 0.0639 & 0.0111 & 0.590 & 0.145 & \underline{0.0151} & \underline{0.417} & 0.111 & \underline{0.0185} & \textbf{0.966} & 0.786 & 0.314 & 1.190 & \underline{132.7} & 4.827 & 2.845 & 0.534 & 0.0677 & 0.931 \\
TTSA3R & 0.357 & 0.0200 & 0.803 & 0.0943 & 0.0097 & \textbf{0.431} & 0.324 & 0.0185 & 0.557 & 0.214 & 0.0212 & 1.049 & 0.569 & 0.232 & \underline{0.946} & \textbf{126.8} & 3.789 & \textbf{1.526} & 0.743 & 0.0637 & \underline{0.814} \\
AFG & 0.195 & 0.0251 & 0.910 & \textbf{0.0507} & 0.0112 & 0.538 & \textbf{0.0938} & 0.0156 & 0.426 & 0.108 & 0.0223 & 0.985 & 0.959 & 0.386 & 1.289 & 141.4 & 4.750 & 4.023 & 0.488 & 0.0751 & 1.011 \\
\midrule
\multicolumn{22}{l}{\textit{Ours}} \\
Slow state alone & \textbf{0.162} & 0.0237 & 0.946 & 0.0792 & 0.0188 & 1.588 & \underline{0.0975} & \textbf{0.0145} & \textbf{0.409} & \textbf{0.0952} & 0.0205 & 0.982 & 0.621 & 0.267 & 1.197 & 157.1 & 5.077 & 5.978 & \underline{0.476} & 0.0751 & 1.276 \\
\ours{} & \underline{0.167} & \textbf{0.0190} & \underline{0.708} & \underline{0.0514} & 0.0114 & 0.453 & 0.0985 & 0.0182 & 0.482 & \underline{0.0982} & 0.0224 & 1.014 & \underline{0.551} & \underline{0.200} & 1.010 & 158.6 & 3.615 & 1.609 & \textbf{0.440} & 0.0632 & \textbf{0.796} \\
\bottomrule
\end{tabular}
}
\placetable{\caption[{Camera pose}]{\textbf{Camera pose.} ATE (m), translational RPE (m) and rotational RPE ($^\circ$) on six datasets (every frame, at most the first 1000 frames per sequence; Sintel in full). Avg.: geometric mean across datasets, for comparing methods (the datasets differ in scale).}\label{tab:P1}}

%% file: sections/supplementary/tables/ROT.tex
\sbox\tabbox{\footnotesize\renewcommand{\arraystretch}{1.05}\setlength{\tabcolsep}{3pt}
\begin{tabular}{@{}l*{12}{c}@{}}
\toprule
 & \multicolumn{4}{c}{\makecell{Stride 1, first 1,000 frames\\(46 sequences)}}
 & \multicolumn{4}{c}{\makecell{Stride 1, first 3,000 frames\\(35 sequences)}}
 & \multicolumn{4}{c}{\makecell{Stride 3, first 1,000 inputs\\(3,000 frames, 35 sequences)}} \\
\cmidrule(lr){2-5}\cmidrule(lr){6-9}\cmidrule(lr){10-13}
\textbf{Method} & \makecell{Median\\($^\circ$) $\downarrow$} & \makecell{Pairs $>$20$^\circ$\\(\%) $\downarrow$} & \makecell{RMSE\\($^\circ$) $\downarrow$} & \makecell{Abs. ori.\\($^\circ$) $\downarrow$} & \makecell{Median\\($^\circ$) $\downarrow$} & \makecell{Pairs $>$20$^\circ$\\(\%) $\downarrow$} & \makecell{RMSE\\($^\circ$) $\downarrow$} & \makecell{Abs. ori.\\($^\circ$) $\downarrow$} & \makecell{Median\\($^\circ$) $\downarrow$} & \makecell{Pairs $>$20$^\circ$\\(\%) $\downarrow$} & \makecell{RMSE\\($^\circ$) $\downarrow$} & \makecell{Abs. ori.\\($^\circ$) $\downarrow$} \\
\midrule
CUT3R & 0.42 & \underline{0.007} & 0.79 & 40.9 & 0.45 & 0.040 & 1.27 & 62.9 & 0.61 & \textbf{0.020} & \underline{1.76} & 36.3 \\
TTT3R & 0.29 & 0.022 & 1.42 & 14.5 & \underline{0.34} & \underline{0.029} & \underline{1.25} & 25.3 & 0.53 & 0.049 & 2.17 & 9.7 \\
FILT3R & \underline{0.27} & 0.011 & \underline{0.75} & 6.3 & \underline{0.34} & 0.052 & 1.55 & 17.5 & \underline{0.52} & 0.089 & 2.67 & 6.3 \\
AFG & 0.28 & 0.013 & 1.40 & \textbf{2.5} & 0.35 & 0.050 & 2.02 & \textbf{3.6} & 0.54 & 0.130 & 3.51 & \textbf{3.0} \\
ReCal3R & \textbf{0.26} & 0.017 & 1.15 & 5.1 & 0.35 & 0.054 & 1.71 & 12.7 & 0.53 & 0.161 & 3.95 & 4.9 \\
TTSA3R & 0.28 & 0.015 & 1.13 & 9.6 & \textbf{0.33} & 0.036 & 1.43 & 21.5 & \underline{0.52} & 0.058 & 2.08 & 10.8 \\
\midrule
Slow state alone & \underline{0.27} & 0.092 & 1.99 & \underline{3.1} & 0.37 & 0.328 & 4.68 & \textbf{3.6} & 0.56 & 0.729 & 8.17 & \underline{3.3} \\
\ours{} & \textbf{0.26} & \textbf{0.002} & \textbf{0.60} & \underline{3.1} & \textbf{0.33} & \textbf{0.013} & \textbf{1.00} & \underline{3.8} & \textbf{0.51} & \underline{0.040} & \textbf{1.48} & \textbf{3.0} \\
\bottomrule
\end{tabular}}
\placetable{\caption[{Rotation errors between adjacent frames}]{\textbf{Rotation errors between adjacent frames.} Held-out ScanNet++ at 30\,fps; sequences with a ground-truth jump are left out, and so are frame pairs across a jump. Median rotation error between adjacent frames, share of frame pairs with an error above 20$^\circ$, root mean square of this error over all frame pairs, and absolute orientation error, taken as the median over frames and then over sequences (the ARE of the other tables takes the mean over sequences instead). Bold: best; underline: second best within each block.}\label{tab:rotfail}}

%% file: sections/supplementary/tex/discussion_v3.tex
\section{Discussion}
\label{supp:dicussion}
This section summarizes how the analyses of the main paper and of this supplement lead to the design of \ours{}.
In Section~\ref{supp:disc_strength}, we show that the overall write strength, rather than its allocation across tokens, governs global accuracy and that its preferred value decreases with the horizon, so \ours{} sets it with an annealing schedule as frames arrive.
In Section~\ref{supp:disc_decoupling}, we discuss how the annealed state makes more large frame-to-frame rotation errors late in a stream, motivating \ours{} to add a fast state without annealing for local tracking and fuse the poses of the two states. In Section~\ref{supp:disc_framework}, we show the generalizability of our approaches.

\subsection{Write Strength and Horizon-Aware Annealing}
\label{supp:disc_strength}

The write rates in Eq.~\eqref{eq:memory_update} decompose into two factors: overall write strength and its allocation across tokens. Changing only the overall strength accounts for nearly all the variation in trajectory error, while changing token allocation has little effect (Finding~3 and Table~\ref{tab:write_level_allocation} of the main paper). The preferred write strength also decreases with sequence length (Finding~1).

This perspective provides a unified view of existing gates. From CUT3R's full replacement to AFG's frame-level gate~\cite{ren2026stateupdate} (Sec.~\ref{supp:disc_afg}), the evaluated methods operate at different mean write strengths, which remain nearly constant after the initial frames on ScanNet++ (Fig.~\ref{fig:afg_case}a). Their relative accuracy changes with the horizon. AFG, which writes the least, achieves the lowest average ATE among existing gates (Fig.~\ref{fig:afg_case}a,b). This is consistent with our finding that weaker writes favor longer horizons, despite differences in their token-wise update rules.

This creates a problem for streaming inference, where the final sequence length is unknown. A low write rate from the beginning can sacrifice short-horizon accuracy, while maintaining a high rate leads to greater long-horizon drift. \ours{} therefore ties the slow state's write strength to the number of processed frames. Its annealing schedule (Eq.~\eqref{eq:decay_schedule}) starts with stronger updates and reduces them as observations accumulate. Since token allocation has little effect on global accuracy, the slow state applies the same rate to all tokens.

\subsection{Long-Term Memory versus Local Tracking}
\label{supp:disc_decoupling}
Global accuracy and local tracking require different demands on the write rate. Global accuracy benefits from a write strength that decreases as observations accumulate. Local tracking, however, requires the state to continuously absorb new motion throughout a stream, which a decaying write strength prevents. As shown in Fig.~\ref{fig:spp60_ate} of the main paper and Fig.~\ref{fig:rotfail_curve}, an annealed state makes more large frame-to-frame rotation errors late in a stream, while methods with higher write rates track local motion well but drift over long horizons. The large rotation errors of the annealed state are rare, and its absolute orientation stays accurate (Table~\ref{tab:rotfail}). A single state cannot satisfy both requirements.

\ours{} resolves this trade-off by decoupling the two roles into separate branches. The \emph{slow state} follows the annealing schedule to provide the long-term pose reference and scene geometry, while the \emph{fast state} maintains a non-decaying write strength to track local motion throughout a stream. \emph{Gated pose fusion} combines them by propagating the pose with the relative motion of the fast state and correcting it toward the slow state whenever their rotations agree. Because each correction is small, frame-to-frame motion is governed by the fast state, and the corrections accumulate over time to keep the trajectory anchored to the slow state. \ours{} thereby retains both the global accuracy of the slow state and the local tracking accuracy of the fast state.

\subsection{Annealing as a Plug-in for Existing Gates}
\label{supp:disc_framework}

Both components of \ours{} can be used with existing gates as modular plug-ins. The \emph{annealing schedule} sets the mean write rate while preserving the gate's token ordering, improving camera pose, reconstruction, and depth (Tables~\ref{tab:PLP}--\ref{tab:D500p} of the main paper; Sec.~\ref{supp:switch_gates}). The \emph{fast state with pose fusion} attaches to any slow state that writes little. AFG provides a concrete example. It maintains a low mean write rate, and adding our fast state reduces its rotational RPE while keeping its ATE comparable (Sec.~\ref{supp:disc_afg}, Fig.~\ref{fig:afg_case}b,c). New token gates, whether hand-designed or learned, can use our annealing schedule, while new write-strength policies can be combined with our fast state and pose fusion.

%% file: sections/supplementary/tex/quants_v1.tex
\section{Additional Quantitative Results}

\subsection{Switching the Annealing Plug-in On and Off at Different Frames}
\label{supp:switch_gates}
\begin{figure}[!htbp]
  \centering
  \includegraphics[width=\textwidth]{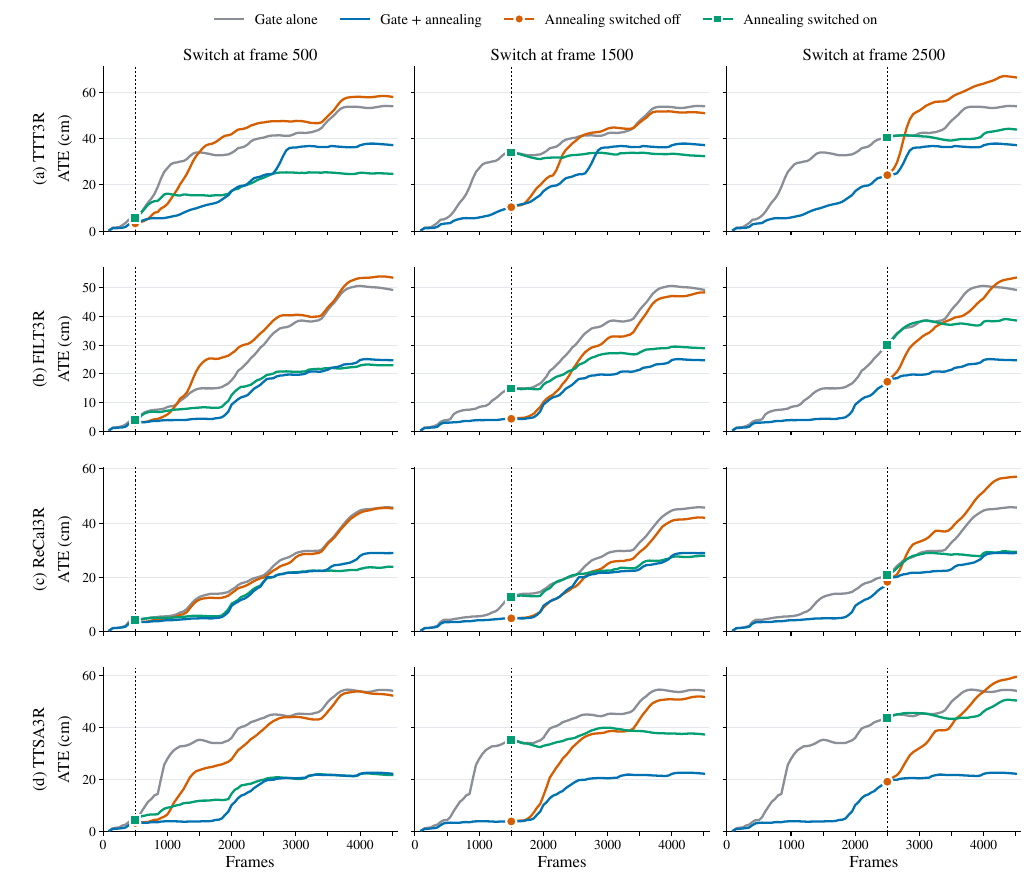}
  \caption{\textbf{Switching the annealing plug-in off and on.} ATE of the first $t$ frames on one ScanNet++ stream at 60\,fps, with the annealing plug-in on \textbf{(a)} TTT3R, \textbf{(b)} FILT3R, \textbf{(c)} ReCal3R and \textbf{(d)} TTSA3R; one switch frame per column (dotted line). Gray: the gate alone; blue: with the plug-in throughout; vermillion: plug-in switched off (circle); green: plug-in switched on (square). Before its switch frame, every switched run is identical to the run it starts from.}%
  \label{fig:switch_gates}
\end{figure}

Figure~\ref{fig:switch} of the main paper switches \ours{} off and on at frame 2,000. Here we repeat this switch with the annealing schedule as a plug-in on four existing gates, TTT3R, FILT3R, ReCal3R and TTSA3R, at frames 500, 1,500 and 2,500 of one ScanNet++ stream at 60\,fps (Fig.~\ref{fig:switch_gates}). Before its switch frame, each switched run is identical to the run it starts from. With the plug-in throughout, the ATE over 4,500 frames falls from 54.0 to 37.2\,cm for TTT3R, from 49.3 to 24.7\,cm for FILT3R, from 45.7 to 28.9\,cm for ReCal3R and from 54.2 to 22.3\,cm for TTSA3R. For all four gates, switching the plug-in off brings the error back to about the level of the gate alone or above it, and switching it on ends below the gate alone at every switch frame; among the three switch frames, switching it on at frame 500 gives the lowest final ATE. The annealing plug-in on AFG is examined in Sec.~\ref{supp:disc_afg}.

\subsection{Hyperparameter Robustness}
\label{supp:robustness}
\begin{figure}[!htbp]
  \centering
  \includegraphics[width=\textwidth]{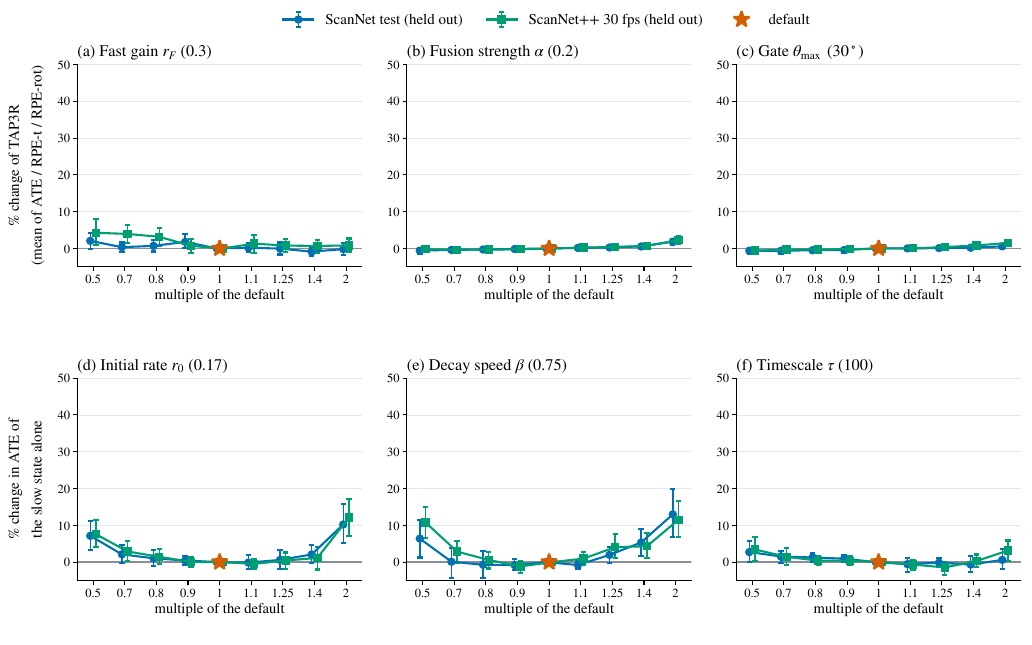}
  \caption{\textbf{Hyperparameter robustness.} Each panel scales one hyperparameter by a factor between 0.5 and 2 and keeps the others at their defaults, on held-out ScanNet test (100 scenes) and ScanNet++ at 30\,fps (46 scenes), both at strides 1 and 3, of up to 4,500 frames; ScanNet++ is screened for ground-truth jumps as in Sec.~\ref{supp:impl_details}. \textbf{(a--c)} \ours{}: change in the mean of ATE, RPE-t and RPE-rot (geometric mean of their ratios to the default). \textbf{(d--f)} Slow state alone: change in ATE; $\beta$ and $\tau$ are scaled with $r_0$ fixed. Each value averages the log ratio to the default over strides and prefix lengths; bars are 95\% intervals from a paired bootstrap over scenes.} %
  \label{fig:supp_robustness}
\end{figure}

The hyperparameters of \ours{} (Sec.~\ref{supp:method_details}) are fixed in all comparisons except Sec.~\ref{supp:recal}. Figure~\ref{fig:supp_robustness} measures how the accuracy changes when they move away from these defaults.

\emph{Fast state and pose fusion.} We scale the gain $r_F$ of Eq.~\eqref{eq:innovation_gain} and the fusion strength $\alpha$ and gate threshold $\theta_{\max}$ of Eq.~\eqref{eq:pose_fusion} by factors between 0.5 and 2 (Fig.~\ref{fig:supp_robustness}a--c). We report the geometric mean of the ratios of ATE, RPE-t and RPE-rot to the default. Between $\times0.5$ and $\times1.4$, $\alpha$ and $\theta_{\max}$ change it by at most 0.8\%, and $\times2$ costs 0.6 to 2.3\%. Over the whole range of $r_F$, it changes by at most 4.3\%: the ATE by at most 1.5\%, the translational RPE by at most 3.5\%, and the rotational RPE most, which rises by 10 to 12\% on ScanNet++ when $r_F$ is lowered by 20\% or more.

\emph{Slow state.} We run the slow state alone and scale $r_0$, $\beta$ and $\tau$ of Eq.~\eqref{eq:decay_schedule} one at a time (Fig.~\ref{fig:supp_robustness}d--f). Scaling $r_0$ by 0.8 to 1.25 changes the ATE by at most 1.4\%, by 0.7 or 1.4 by at most 2.9\%, and by 0.5 or 2 by 7 to 12\%. With $r_0$ fixed, $\beta$ changes the ATE by at most 1.2\% within 10\% of its default, by 2.0 to 5.3\% at $\times1.25$ and $\times1.4$, and by 6 to 13\% at $\times0.5$ and $\times2$, since it then also changes the level of the write rate. The timescale $\tau$ changes the ATE by at most 3.4\% over the whole range.

In both states, accuracy depends mainly on the level of the write rate and tolerates a range around the default. This agrees with the role of the write strength in Sec.~\ref{supp:disc_strength}.

\subsection{Cross-dataset Recalibration}
\label{supp:recal}
All other comparisons use the hyperparameters of Sec.~\ref{supp:method_details}. We test how far they carry on six other datasets, none of which is used to select these hyperparameters: Map-free~\cite{arnold2022mapfree} (hand-held, outdoor), Boreas~\cite{burnett2023boreas} (driving, long sequences), Ego-Exo4D~\cite{grauman2024egoexo4d} (head-mounted), TartanAir~\cite{wang2020tartanair} (synthetic), KITTI~\cite{geiger2012kitti} (driving) and NRGBD~\cite{azinovic2022nrgbd} (indoor). On each dataset we then re-select the hyperparameters of \ours{} on about 10\% of the scenes and evaluate on the remaining ones; the baselines keep their released settings. We use 10, 11 and 9 sequences of Boreas, KITTI and NRGBD, so each sequence calibrates in turn and we average over these splits.

\sbox\tabbox{\footnotesize\renewcommand{\arraystretch}{1.05}\setlength{\tabcolsep}{1.5pt}
\begin{tabular}{@{}lccc|ccc|ccc|ccc|ccc|ccc|ccc@{}}
\toprule
 & \multicolumn{3}{c}{\textbf{Map-free}} & \multicolumn{3}{c}{\textbf{Boreas}} & \multicolumn{3}{c}{\textbf{Ego-Exo4D}} & \multicolumn{3}{c}{\textbf{TartanAir}} & \multicolumn{3}{c}{\textbf{KITTI}} & \multicolumn{3}{c}{\textbf{NRGBD}} & \multicolumn{3}{c}{\textbf{Avg.}} \\
\cmidrule(lr){2-4} \cmidrule(lr){5-7} \cmidrule(lr){8-10} \cmidrule(lr){11-13} \cmidrule(lr){14-16} \cmidrule(lr){17-19} \cmidrule(lr){20-22}
\textbf{Method} & ATE $\downarrow$ & \makecell{RPE\\trans $\downarrow$} & \makecell{RPE\\rot $\downarrow$} & ATE $\downarrow$ & \makecell{RPE\\trans $\downarrow$} & \makecell{RPE\\rot $\downarrow$} & ATE $\downarrow$ & \makecell{RPE\\trans $\downarrow$} & \makecell{RPE\\rot $\downarrow$} & ATE $\downarrow$ & \makecell{RPE\\trans $\downarrow$} & \makecell{RPE\\rot $\downarrow$} & ATE $\downarrow$ & \makecell{RPE\\trans $\downarrow$} & \makecell{RPE\\rot $\downarrow$} & ATE $\downarrow$ & \makecell{RPE\\trans $\downarrow$} & \makecell{RPE\\rot $\downarrow$} & ATE $\downarrow$ & \makecell{RPE\\trans $\downarrow$} & \makecell{RPE\\rot $\downarrow$} \\
\midrule
CUT3R & 0.5755 & \underline{0.0639} & \textbf{2.413} & 34.01 & \underline{1.263} & 1.195 & 0.2399 & \textbf{0.0426} & \textbf{7.454} & 5.929 & \underline{0.2211} & \underline{0.8850} & 41.53 & \underline{2.219} & \underline{1.759} & 0.3193 & 0.0192 & 0.4619 & 2.678 & 0.1786 & 1.578 \\
TTT3R & 0.3393 & 0.0673 & 2.575 & 29.15 & 1.450 & 1.243 & 0.2108 & 0.0536 & 8.172 & 2.720 & 0.2446 & 1.057 & 30.39 & 2.387 & 1.889 & 0.1190 & 0.0138 & 0.1913 & 1.654 & 0.1866 & 1.467 \\
FILT3R & 0.2578 & 0.0711 & 2.684 & 28.77 & 1.525 & 1.342 & 0.1956 & 0.0587 & 8.395 & \textbf{2.230} & 0.2628 & 1.372 & \underline{28.88} & 2.975 & 2.236 & 0.0711 & \underline{0.0123} & 0.2231 & 1.371 & 0.1986 & 1.657 \\
ReCal3R & 0.2544 & 0.0741 & 2.711 & 30.18 & 1.956 & 1.840 & 0.1992 & 0.0634 & 8.978 & 2.430 & 0.3331 & 1.467 & 30.95 & 3.632 & 2.474 & 0.0646 & \textbf{0.0121} & 0.2350 & 1.397 & 0.2263 & 1.835 \\
TTSA3R & 0.3016 & 0.0673 & 2.565 & \textbf{27.80} & 1.282 & \underline{0.9797} & 0.2025 & 0.0519 & 7.836 & \underline{2.419} & 0.2231 & 0.9579 & \textbf{27.74} & 2.431 & 1.927 & 0.0837 & 0.0127 & \underline{0.1743} & 1.456 & \underline{0.1771} & \underline{1.360} \\
AFG & 0.2464 & 0.0801 & 2.652 & 32.75 & 3.262 & 3.011 & \textbf{0.1808} & 0.0612 & 8.292 & 2.743 & 0.4474 & 1.762 & 31.67 & 4.477 & 2.889 & \underline{0.0513} & 0.0131 & 0.2056 & 1.366 & 0.2736 & 2.027 \\
\midrule
\ours{} (default) & \textbf{0.2347} & 0.0657 & 2.539 & 32.44 & 1.576 & 1.018 & \underline{0.1850} & 0.0556 & 7.766 & 2.596 & 0.2455 & 1.117 & 32.13 & 2.604 & 1.788 & 0.0543 & 0.0125 & \textbf{0.1668} & \underline{1.362} & 0.1892 & 1.373 \\
\ours{} (re-calibrated) & \underline{0.2376}\,$\uparrow$ & \textbf{0.0634}\,$\downarrow$ & \underline{2.518}\,$\downarrow$ & \underline{28.49}\,$\downarrow$ & \textbf{1.163}\,$\downarrow$ & \textbf{0.8728}\,$\downarrow$ & 0.1877\,$\uparrow$ & \underline{0.0516}\,$\downarrow$ & \underline{7.477}\,$\downarrow$ & 2.487\,$\downarrow$ & \textbf{0.1965}\,$\downarrow$ & \textbf{0.8254}\,$\downarrow$ & 30.32\,$\downarrow$ & \textbf{2.146}\,$\downarrow$ & \textbf{1.588}\,$\downarrow$ & \textbf{0.0499}\,$\downarrow$ & \textbf{0.0121}\,$\downarrow$ & 0.1821\,$\uparrow$ & \textbf{1.298}\,$\downarrow$ & \textbf{0.1640}\,$\downarrow$ & \textbf{1.256}\,$\downarrow$ \\
\bottomrule
\end{tabular}}
\placetable{\caption{\textbf{Re-calibration on new datasets.} ATE (m), translational RPE (m) and rotational RPE ($^\circ$) on the held-out streams. Strides 1 and 3; prefixes of 100, 200, 300, 500, 1,000, 2,000 and 3,000 inputs, and a stream that ends between two prefixes enters with its full length (inputs capped at 3,000; at stride 3, Boreas 1,500 and Ego-Exo4D 1,000; KITTI 1,000). Each value is a geometric mean over the streams of each stride and prefix, then over these cells with equal weight. These values are not comparable with those of Table~\ref{tab:P1}. Default: the hyperparameters of Sec.~\ref{supp:method_details}; Re-calibrated: selected on the calibration scenes of each dataset. Arrows: re-calibrated higher ($\uparrow$) or lower ($\downarrow$) than default. Avg.: geometric mean over the six datasets.}\label{tab:recal}}

\paragraph{Search space.}
We search a grid of designs: every combination of several fast gains $r_F$ (Eq.~\eqref{eq:innovation_gain}), slow schedules, fusion strengths $\alpha$ and gate thresholds $\theta_{\max}$ (Eq.~\eqref{eq:pose_fusion}). The slow schedules scale $r_0$ and $r_{\min}$ of Eq.~\eqref{eq:decay_schedule} by a common factor or change $\beta$. The default hyperparameters are one of the designs.

\paragraph{Selection.}
A design $d$ is scored on the calibration scenes under a set $\mathcal{C}$ of conditions, each one frame stride and one prefix length. Let $\rho_k(d,c)$ be the error of $d$ in metric $k$ (ATE, RPE-t or RPE-rot) divided by the lowest error among the baselines, each a geometric mean over the streams of condition $c$. The loss is the mean log ratio,
\begin{equation}
  L(d)=\frac{1}{3\,|\mathcal{C}|}\sum_{c\in\mathcal{C}}\sum_{k}\log\rho_k(d,c).
  \label{eq:recal_loss}
\end{equation}
With few calibration scenes this loss is noisy, so we do not take its minimum over the designs. We fit a quadratic model of the loss in the design parameters: the mean surface of a pool of other datasets (ScanNet, ScanNet++, TUM-dyn, 7-Scenes, Bonn, KITTI and Sintel, without the target), plus a ridge-shrunk deviation fitted on the calibration scenes. We then select the design with the lowest mean plus one standard deviation over a bootstrap of the calibration scenes; with one calibration sequence, this is the lowest fitted loss.

\paragraph{Results.}
\emph{Default hyperparameters.} We rank each \ours{} row against the six baselines. Without re-calibration, \ours{} already has a lower average ATE than every baseline, and its average rotational RPE is second only to TTSA3R (Table~\ref{tab:recal}).

\emph{Re-calibration.} Re-calibration keeps the network frozen and fits a response surface to the labeled errors of a few calibration scenes to select inference hyperparameters; its objective weighs ATE, RPE-t and RPE-rot equally (Eq.~\eqref{eq:recal_loss}), the three metrics of Table~\ref{tab:recal}. It lowers RPE-t on every dataset and RPE-rot on all but one, and gives the lowest average ATE, RPE-t and RPE-rot of all methods. After re-calibration, \ours{} ranks first or second among itself and the six baselines in RPE-t and RPE-rot on every dataset. We observe that re-calibration helps most where the default transfers least, on Boreas, TartanAir and KITTI; on the driving datasets Boreas and KITTI, where the default ranks fifth and sixth in ATE, it raises the ATE rank to second and third. The selected designs adjust both components of \ours{}: the write strength of the slow state, and the fast gain and fusion gate of the local tracker, with a tighter gate in all but one split.

%% file: sections/supplementary/tex/quals_v1.tex
\section{Additional Qualitative Results}

\label{supp:more_recon}
\begin{figure}[!tp]
  \centering
  \begin{tikzpicture}
    \node[anchor=south west, inner sep=0] (img) at (0,0) {\includegraphics[width=\textwidth,height=0.88\textheight,keepaspectratio]{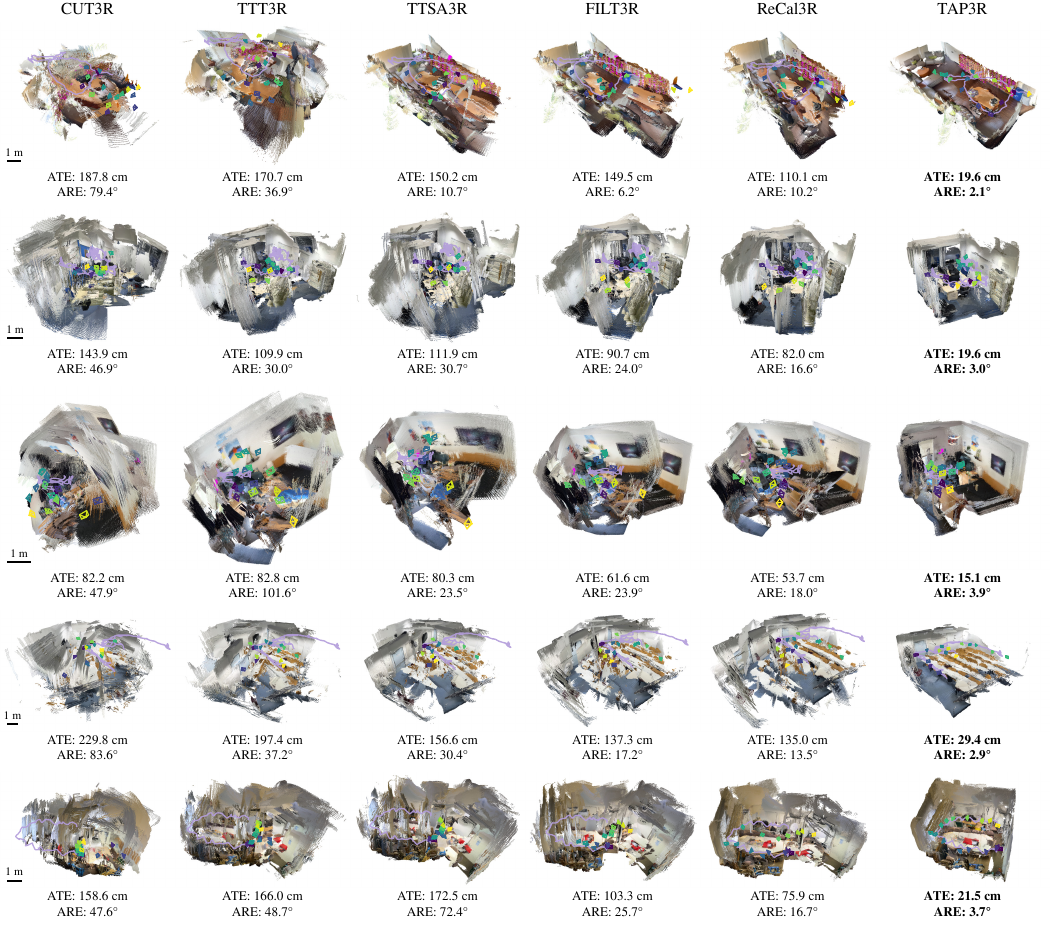}};
    \begin{scope}[x={(img.south east)}, y={(img.north west)}]
      \draw[black!35, line width=0.6pt] (0.8375, 0) -- (0.8375, 1);   %
    \end{scope}
  \end{tikzpicture}
  \caption{\textbf{Reconstruction of five more ScanNet++ streams at 60\,fps.} Drawn as Fig.~\ref{fig:recon3d} of the main paper: each method's own point maps, its predicted cameras (coloured by time, from dark purple at the first frame to yellow at the last), and the ground-truth camera path in light purple, seen from the same viewpoint and at the same scale within each row, with the translation error (ATE) and rotation error (ARE) of the predicted cameras below each panel; bold: best in each row.}%
  \label{fig:supp_recon3d}
\end{figure}

Figure~\ref{fig:supp_recon3d} adds five ScanNet++ streams to Fig.~\ref{fig:recon3d} of the main paper, in the same layout. Among the 42 streams of at least 4,500 frames, ranked by the ATE of \ours{}, they are one stream at rank 19 and four streams (ranks 8, 18, 24 and 35) from the 20 where the lead of \ours{} over the best baseline is largest. On all five, \ours{} keeps the layout of the room, while the baselines stretch or duplicate parts of it as their cameras drift.

%% file: sections/supplementary/tex/imple_details_v1.tex
\section{Additional Method Details}

\label{supp:method_details}
\label{app:method_details}
We state the omitted details of our method here. 

\paragraph{Schedule calibration.}
The power-law schedule in Eq.~\eqref{eq:decay_schedule} is inspired by step sizes in stochastic approximation~\cite{robbins1951stochastic,hoffman2010online}. We select its parameters $\psi=(r_0,\tau,\beta,r_{\min})$ on ScanNet training scans across 17 stride--horizon conditions. Let $\mathcal C_{\mathrm{train}}$ denote these conditions and $\mathcal R$ the tested constant write rates. For condition $c$, $E_c(r_\psi)$ is mean ATE under the candidate schedule $r_\psi$, and $E_c(\rho)$ is mean ATE under a constant rate $\rho$. Calibration minimizes the largest relative error increase over the best tested constant in any training condition:
\begin{equation}
  \min_{\psi}\;\max_{c\in\mathcal C_{\mathrm{train}}}
  \left[\frac{E_c(r_\psi)}{\min_{\rho\in\mathcal R}E_c(\rho)}-1\right].
  \label{eq:rate_calibration}
\end{equation}
The selected values are $r_0=0.17$, $\tau=100$, $\beta=0.75$, and $r_{\min}=0.01$, fixed across evaluation contexts. Frame zero uses a full write.

\paragraph{Applying the annealing schedule to existing gates.}
Given native token gains $g_{t,i}\in(0,1)$, we shift their logits by a shared scalar $b_t$:
\begin{equation}
  \begin{aligned}
    r_{t,i}&=\operatorname{sigmoid}\!\left(\operatorname{logit}(g_{t,i})+b_t\right),\\
    \frac{1}{N}\sum_{i=1}^{N}r_{t,i}&=\rdecay(t).
  \end{aligned}
  \label{eq:decay_gate}
\end{equation}
At each step, $b_t$ is chosen to satisfy the mean constraint. This shift preserves token ordering while setting the overall write rate. We evaluate it on camera pose, reconstruction and video depth in Tables~\ref{tab:PLP}--\ref{tab:D500p} of the main paper. Table~\ref{tab:write_level_allocation} of the main paper instead rescales the native rates by a common factor (Sec.~\ref{supp:impl_details}); no rate exceeded 1.

\paragraph{Fast-state updates.}
The fast branch measures candidate--memory discrepancy and converts it to a token-specific gain:
\begin{equation}
  \begin{aligned}
    e_{t,i}&=\|\widetilde H^F_{t,i}-H^F_{t-1,i}\|_2,\\
    r^F_{t,i}&=\operatorname{clip}\!\left(
      r_F\frac{e_{t,i}}{\max(\bar e_t,\epsilon)},\;r^F_{\min},\;r^F_{\max}\right).
  \end{aligned}
  \label{eq:innovation_gain}
\end{equation}
Here $\bar e_t$ averages over tokens, $r_F$ sets the gain scale, $r^F_{\min}$ and $r^F_{\max}$ bound the gain, and $\epsilon$ prevents division by zero. Clipping means the final mean gain need not equal $r_F$. We select $r_F=0.3$ on training scans and fix $r^F_{\min}=0.01$, $r^F_{\max}=0.95$, and $\epsilon=10^{-12}$.

\paragraph{Pose fusion.}
Let $T_t^b=(R_t^b,p_t^b)\in\mathrm{SE}(3)$, $b\in\{F,S\}$, denote branch camera-to-world poses. We initialize $T_0=T_0^S$ and propagate with fast relative motion using Eq.~\eqref{eq:pose_propagation}. Writing the propagated pose as $\widehat{T}_t^F=(\widehat{R}_t^F,\widehat{p}_t^F)$, the correction is
\begin{equation}
  \begin{aligned}
    \alpha_t&=\alpha\,\mathbf{1}\!\left[\angle(\left(\widehat{R}_t^F\right)^\top R_t^S)\leq\theta_{\max}\right],\\
    R_t&=\widehat{R}_t^F\exp\!\left[\alpha_t\log(\left(\widehat{R}_t^{F}\right)^\top R_t^S)\right],\\
    p_t&=(1-\alpha_t)\widehat{p}_t^F+\alpha_t p_t^S.
  \end{aligned}
  \label{eq:pose_fusion}
\end{equation}
The strength $\alpha$ controls correction toward the slow pose. The threshold $\theta_{\max}$ disables both rotation and translation correction when rotational disagreement is too large. Rotation interpolation uses $\log/\exp$ within $\mathrm{SO}(3)$ to keep rotations valid. We use $\alpha=0.2$ and $\theta_{\max}=30^\circ$. 

\paragraph{Inference algorithm.}
Algorithm~\ref{alg:decay_plus} summarizes \ours{}, with \textsc{SlowUpdate} implementing the annealed slow state. Here $z_t$ denotes encoded image features, $P_t$ denotes camera-frame points, and \textsc{Decode} includes the frozen decoder and prediction heads. \textsc{Decode} also reads and updates CUT3R's pose memory, which is written in full at every frame and kept separately per branch; we omit it from the pseudocode.

\input{sections/algs/tap3r/tap3r_v1}

\section{Evaluation Protocol}

\label{supp:impl_details}
This section gives the evaluation details referred to in the main paper: the data of each evaluation, the metrics, and the screening of the ScanNet++ ground truth. All methods run on the same frozen CUT3R checkpoint and on the same input frames. \ours{} uses the hyperparameters of Sec.~\ref{supp:method_details} in all comparisons; only Secs.~\ref{supp:robustness} and~\ref{supp:recal} vary them.

\begin{table}[!htbp]
  \centering
  \captionsetup{width=\linewidth}
  \caption{\textbf{Data of each evaluation.} Number of streams and the frames used. A prefix is the first $T$ frames of a stream. Where a range is given, fewer streams reach the longer prefixes. The datasets of the re-calibration experiment are described in Sec.~\ref{supp:recal}.}
  \label{tab:eval_data}
  \footnotesize
  \renewcommand{\arraystretch}{0.95}
  \setlength{\tabcolsep}{5pt}
  \begin{tabularx}{\linewidth}{@{}lllcX@{}}
  \toprule
  \textbf{Evaluation} & \textbf{Results} & \textbf{Dataset} & \textbf{Streams} & \textbf{Frames used} \\
  \midrule
  Camera pose & Tables~\ref{tab:afg_pose}, \ref{tab:P1} & ScanNet~\cite{dai2017scannet} & 100 & every frame, at most the first 1,000 \\
   & & TUM-dyn~\cite{sturm2012benchmark} & 8 & every frame, at most the first 1,000 \\
   & & 7-Scenes~\cite{shotton2013scene} & 18 & every frame, at most the first 1,000 \\
   & & Bonn~\cite{palazzolo2019refusion} & 26 & every frame, at most the first 1,000 \\
   & & KITTI~\cite{geiger2012kitti} & 11 & every frame, at most the first 1,000 \\
   & & Sintel~\cite{butler2012sintel} & 21 & every frame, full clip \\
  \midrule
  Long horizon & Fig.~\ref{fig:afg_long} & ScanNet++~\cite{yeshwanth2023scannetpp}, 60\,fps & 46--42 & every frame, prefixes of 500 to 4,500 frames \\
   & & TUM RGB-D, static & 10 & every frame, prefixes of 500 to 2,500 frames \\
  \midrule
  Rotation errors & Table~\ref{tab:rotfail} & ScanNet++, 30\,fps & 46--35 & every frame or every third frame, prefixes of 1,000 and 3,000 frames \\
  \midrule
  3D reconstruction & Table~\ref{tab:afg_recon} & 7-Scenes & 18 & every second frame, full sequence \\
   & & NRGBD~\cite{azinovic2022nrgbd} & 9 & every second frame, full sequence \\
  \midrule
  Video depth & Table~\ref{tab:D500p} of the main paper & Sintel & 23 & every frame, full clip \\
   & & Bonn & 5 & every frame, at most 500 frames from frame 30 \\
  \bottomrule
  \end{tabularx}
\end{table}

\paragraph{Data.}
Table~\ref{tab:eval_data} lists the streams of each evaluation. The camera pose evaluation uses the test scenes of ScanNet and, on all datasets, at most the first 1,000 frames of each sequence. The long-horizon evaluation cuts each stream to prefixes of increasing length; on TUM RGB-D it uses the 10 static sequences with at least 2,500 frames and ground truth on at least half of them, the same sequences at every length.

\paragraph{Metrics.}
ATE is the error of the camera positions after a Sim(3) alignment of the predicted trajectory to the ground truth; each prefix is aligned on its own frames. ARE is the angle between the predicted and the ground-truth orientation of a frame after removing the constant rotation offset that best fits the sequence, and we take its median over the frames of a stream. RPE is the translation and rotation error of the relative pose between adjacent frames. Unless a caption states otherwise, the value of a dataset is the mean over its streams, and \emph{Avg.} is a geometric mean across datasets.

\paragraph{Ground-truth screening on ScanNet++.}
The evaluated ScanNet++ scenes are held out: the annealing schedule was calibrated before these scenes were run. Their ground truth is the ARKit trajectory of the iPhone, which comes from on-device tracking and can jump when this tracking fails. We screen it at three levels, with thresholds fixed from the ground truth alone before any method was run. First, a scene is dropped if it has no COLMAP~\cite{schoenberger2016sfm} reconstruction or if its ARKit trajectory disagrees with this reconstruction (position RMSE above 0.2\,m after Sim(3) alignment, or median relative rotation error above 2$^\circ$); this removes 3 of the 50 scenes. Second, a step of more than 0.5\,m between two consecutive frames at 60\,fps counts as a tracking failure, and a stream is left out at length $T$ if such a step falls within its first $T$ frames; this affects four scenes. Third, RPE skips every pair of evaluated frames whose interval contains a step above 0.05\,m, while ATE keeps all frames. The same rules apply at 30 and 60\,fps.

\paragraph{Write-rate analysis.}
This paragraph gives the details of Sec.~\ref{sec:write_rate_analysis} of the main paper. The 17 calibration conditions of Sec.~\ref{supp:method_details} are the first $T$ inputs of ScanNet training scans at stride 1, with ten lengths from 100 to 4,500, and at stride 3, with seven lengths from 100 to 1,500 inputs (4,500 frames). The tested constants $\mathcal R$ are 0.01, 0.02, 0.03, 0.04, 0.05, 0.075, 0.1, 0.15 and 0.2. The bracketed term of Eq.~\eqref{eq:rate_calibration} is the regret of the main paper, and 0.04 is the constant in $\mathcal R$ with the smallest worst-case regret. Linear, Step and Exp.\ in Table~\ref{tab:write_rate_schedules} of the main paper share $r_0=0.17$, $r_{\min}=0.01$ and the full write at frame zero with the annealing schedule: $\max(0.01,\,0.17-0.16\,t/700)$, $\max(0.01,\,0.17\cdot0.5^{\lfloor t/200\rfloor})$ and $\max(0.01,\,0.17\,e^{-t/400})$, with 700, 200 and 400 selected by the same criterion, predicted from the constant-rate runs. In that table, ScanNet++ uses the held-out streams at 30\,fps that reach 4,500 frames without a ground-truth jump, TUM RGB-D the static sequences with ground truth over their first 1,500 frames, and ARKitScenes~\cite{baruch2021arkitscenes} the longest capture of each venue in its Validation split; each dataset keeps the same streams at every length. The six sets of Table~\ref{tab:write_level_allocation} of the main paper are ScanNet test scans at stride 3 (100 streams, at most 1,000 inputs), 7-Scenes, TUM-dyn and Bonn (18, 8 and 26 streams, at most 1,000 frames), and ScanNet++ at 30\,fps at 1,000 and 3,000 frames (46 and 35 streams). Ratios to CUT3R and to the original gate are geometric means of per-stream ratios, and Table~\ref{tab:write_level_allocation} averages its six sets with equal weight. There, the annealed level scales the rates of a gate by a common factor in each frame so that their mean is $\rdecay(t)$, which keeps their proportions; the plug-in of Tables~\ref{tab:PLP}--\ref{tab:D500p} uses the logit shift of Eq.~\eqref{eq:decay_gate}.

%% file: sections/algs/tap3r/tap3r_v1.tex
\begin{algorithm}[tb]
  \caption{\ours{} 
  }
  \label{alg:decay_plus}
  \small
  \begin{algorithmic}[1]
    \Require Frozen backbone and fixed method parameters.
    \Function{SlowUpdate}{$z_t,H^S_{t-1},t$}
      \State $(\widetilde H_t^S,T_t^S,P_t^S)\gets\Call{Decode}{z_t,H^S_{t-1}}$
      \State $r_t\gets 1$ if $t=0$, else $\rdecay(t)$ (Eq.~\eqref{eq:decay_schedule})
      \State $H_t^S\gets(1-r_t)H_{t-1}^S+r_t\widetilde H_t^S$
      \State \Return $(H_t^S,T_t^S,P_t^S)$
    \EndFunction
    \Statex
    \Procedure{\ours{}}{image stream $I_0,I_1,\ldots$}
      \State $z_0\gets\Call{Encode}{I_0}$
      \State $H_{\mathrm{init}}\gets\Call{InitState}{}$
      \State $(\widetilde H_0,T_0,P_0)\gets\Call{Decode}{z_0,H_{\mathrm{init}}}$
      \State $H_0^S\gets\widetilde H_0$; $H_0^F\gets\widetilde H_0$; $T_0^F\gets T_0$
      \State \textbf{output} $T_0$ and $\{R_0x+p_0:x\in P_0\}$
      \For{each incoming frame $I_t$, $t\geq1$}
        \State $z_t\gets\Call{Encode}{I_t}$
        \State $(H_t^S,T_t^S,P_t^S)\gets\Call{SlowUpdate}{z_t,H_{t-1}^S,t}$
        \State $(\widetilde H_t^F,T_t^F,\_)\gets\Call{Decode}{z_t,H_{t-1}^F}$
        \State Compute $r^F_{t,i}$ by Eq.~\eqref{eq:innovation_gain}
        \State Update $H_t^F$ by Eq.~\eqref{eq:memory_update} using $r^F_{t,i}$
        \State $\widehat{T}_t^F\gets T_{t-1}(T_{t-1}^F)^{-1}T_t^F$
        \State Correct $\widehat{T}_t^F$ toward $T_t^S$ by Eq.~\eqref{eq:pose_fusion} to get $T_t$
        \State \textbf{output} $T_t$ and $\{R_tx+p_t:x\in P_t^S\}$
      \EndFor
    \EndProcedure
  \end{algorithmic}
\end{algorithm}